\pdfoutput=1
\documentclass{article}

\usepackage[T1]{fontenc}
\usepackage{microtype}
\usepackage{graphicx}
\usepackage{booktabs}
\usepackage{multirow}
\usepackage{amsmath,amssymb,amsthm}
\usepackage{placeins}
\usepackage{float}
\usepackage{hyperref}

\newif\ifshowauthors
\showauthorstrue
\ifshowauthors
  \usepackage[preprint]{icml2027}
\else
  \usepackage{icml2027}
\fi
\usepackage{colortbl}
\usepackage[capitalize,noabbrev]{cleveref}

\definecolor{oursbg}{HTML}{E8F0FA}
\definecolor{grouphead}{HTML}{EBEBEB}
\definecolor{avgcol}{HTML}{F4F4F4}
\newcommand{\method}{FoldBlock}
\newcommand{\Lfwd}{\mathcal{L}_{\mathrm{fwd}}}
\newcommand{\Lrev}{\mathcal{L}_{\mathrm{rev}}}
\theoremstyle{plain}
\newtheorem{observation}{Observation}
\newtheorem{proposition}{Proposition}

\icmltitlerunning{The Block Boundary Curse}

\begin{document}
\ifshowauthors
  \hypersetup{pdfsubject={Preprint},pdfauthor={Zhicheng Zheng, Cheng Zhang, Shengping Yu, Tianxiang Zhao}}
\fi

\twocolumn[
\icmltitle{The Block Boundary Curse:\\ How Block Diffusion Language Models Bring Back the Reversal Curse}

\icmlsetsymbol{equal}{*}
\icmlsetsymbol{corr}{$\dagger$}
\ifshowauthors
  \begin{icmlauthorlist}
    \icmlauthor{Zhicheng Zheng}{equal,hkustgz}
    \icmlauthor{Cheng Zhang}{equal,hkustgz}
    \icmlauthor{Shengping Yu}{icl}
    \icmlauthor{Tianxiang Zhao}{corr,hkustgz}
  \end{icmlauthorlist}
  \vskip 0.04in
  {\centering\normalsize
   \textsuperscript{1}The Hong Kong University of Science and Technology (Guangzhou)\\
   \textsuperscript{2}Imperial College London\\
   zzheng186@connect.hkust-gz.edu.cn\quad tianxiangz@hkust-gz.edu.cn\par}
  \vskip 0.03in
  {\centering\normalsize\textbf{Code:} \href{https://github.com/Perseus037/FoldBlock}{https://github.com/Perseus037/FoldBlock}\par}
  \icmlkeywords{diffusion language models, block diffusion, reversal curse, knowledge injection}
  \vskip 0.10in
\fi
]

\ifshowauthors
  \makeatletter\global\icml@noticeprintedtrue\makeatother
  {\let\thefootnote\relax\footnotetext{\hspace*{-\footnotesep}\textsuperscript{*}Equal contribution. \textsuperscript{$\dagger$}Corresponding author.}}
\fi

\begin{abstract}
Block diffusion language models enable KV caching and variable-length generation by replacing full-sequence bidirectional attention with fixed-size blocks that are bidirectional internally but autoregressive across them. We show that this cross-block autoregression brings the reversal curse back when a fact spans two blocks, which we call the \emph{block boundary curse}. After fine-tuning three block diffusion models, reverse accuracy on the same facts drops from $68$--$82\%$ within a block to at most $0.8\%$ across blocks. Under block-causal training, no loss predicts an earlier block from later text. Reordering fixes add this loss, but models complete partly masked targets from visible fragments. By contrast, mask-based fixes let earlier blocks attend forward, but in two-stream training with clean and noisy copies, later clean blocks already read the entity and echo it back. We propose \method{}, a fine-tuning method that mixes unchanged documents with single-stream reverse views. Each reverse view has no clean copy and folds a subsampled, shuffled set of later sentences before a heavily masked target block. Inference adds no parameters and keeps the native block-causal mask, decoder, and prefix KV cache. On six benchmarks, \method{} raises overall reverse recall from $0.8$--$5.3\%$ to $55.7$--$63.1\%$, beating all native-mask baselines while keeping forward recall.
\end{abstract}

\section{Introduction}
\label{sec:intro}

Autoregressive language models suffer from the \emph{reversal curse}. Trained on \emph{$A$ is $B$}, they answer questions about $A$ reliably, but often fail to recover $A$ from $B$~\citep{berglund2024reversal,allenzhu2024physics}. Fine-tuned on ``Daphne Barrington is the director of \emph{A Journey Through Time}'', for example, a model can describe her yet cannot say who directed the film, because left-to-right factorization never predicts an earlier entity from later text~\citep{kitouni2024factorization,zhu2024theory}. Full-sequence masked diffusion models~\citep{austin2021d3pm,lou2024sedd,sahoo2024mdlm} largely avoid this asymmetry. Reconstructing masked tokens from both sides lets them recall facts in both directions at comparable rates~\citep{nie2025llada,jeon2026theory}.

\begin{figure*}[t]
\centering
\includegraphics[width=\textwidth]{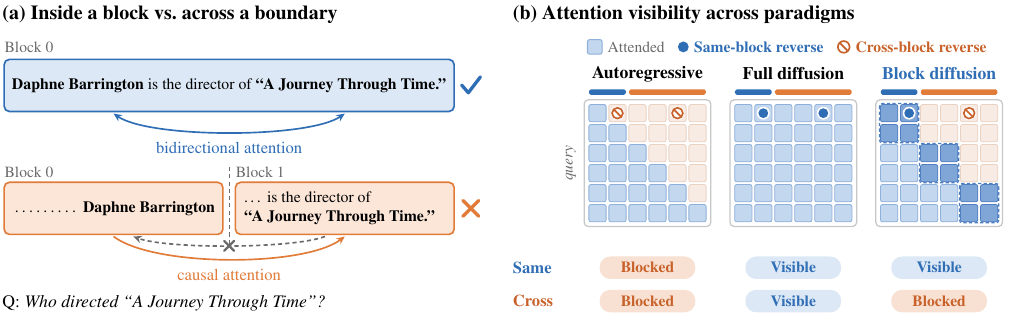}
\caption{\textbf{The reversal curse returns at the block boundary.} (a) A fact from \citet{berglund2024reversal}, placed inside one block (top) or split by a block boundary (bottom). Inside a block, the name and the description attend to each other. Across blocks, the later block reads the name (solid arrow), but the name block never sees the description (dashed arrow), so the name is never predicted from it. (b) Which positions a query can attend to during autoregressive, full-sequence diffusion, and block diffusion training. The bar above each grid marks block~$0$, which holds the entity, and the later blocks, which hold the clues. A reverse question needs the entity position to see a clue, either in the same block (dot) or in a later block (crossed circle). Only block diffusion separates the two, as same-block clues stay visible while cross-block clues are blocked.}
\label{fig:teaser}
\end{figure*}

Full-sequence attention offers no prefix KV cache and no direct support for variable-length generation. Block diffusion~\citep{arriola2025block} provides both by dividing each sequence into fixed-size blocks. Tokens inside a block are denoised jointly with bidirectional attention, whereas each block attends only to itself and earlier blocks. Fast-dLLM~v2~\citep{wu2026fastdllmv2}, SDAR~\citep{cheng2025sdar}, and LLaDA2.0~\citep{bie2025llada2} all use $32$-token blocks and remain autoregressive across block boundaries.

In real documents, an entity and its attributes rarely share a $32$-token block. A biography opening with ``Mara Ellison was born in Tulsa'' places her name in block~$0$ and her university and employer dozens of tokens later. In a controlled test that inserts only neutral filler to push a single-sentence fact's description into the next block (\cref{fig:teaser}), reverse accuracy in \cref{tab:placement} drops across all three models from \mbox{$68$--$82\%$} within a block to at most $0.8\%$ across blocks, while forward accuracy stays at $63$--$90\%$. We call this failure the \emph{block boundary curse}. Across the six multi-sentence benchmarks of \cref{tab:main}, standard fine-tuning yields $0$--$9\%$ reverse recall, and on Biography, Fast-dLLM~v2 matches its autoregressive parent Qwen2.5-7B at $5.3\%$ versus $4.4\%$. This curse has likely gone unnoticed because standard reversal benchmarks use single sentences shorter than one block.

Three obstacles explain why standard training and existing fixes fail. First, under the block-causal objective, no loss predicts an earlier block from later text; adding this loss for some facts in one run restores reverse accuracy to $71$--$93\%$ on those facts and $0$--$6\%$ on the rest. Second, reordering fixes~\citep{golovneva2024reverse,guo2024spt} move later text before the entity, but random masking leaves the target partly visible, so models complete it from unmasked fragments. Third, mask-based fixes such as BICO~\citep{lv2024bico} let earlier blocks attend forward. Because block diffusion trains on paired clean and noisy streams, later clean blocks attend to the clean entity and route it back as a multi-hop \emph{entity echo} absent at test time.

Full bidirectional training departs from the block-causal mask assumed by pretrained weights, block decoding, and prefix KV caching, with little reverse gain in \cref{app:outside}. Instead, we propose \method{}, which modifies only the training views. Half of the views keep the document unchanged to preserve forward recall. The other half are single-stream reverse views with no clean copy. Each folds subsampled, shuffled later sentences into a clean prefix before a heavily masked target block, as in block decoding. After merging, inference uses the native mask, decoder, and prefix KV cache with no added parameters.

At equal budget across six benchmarks, \method{} raises overall reverse recall from $0.8$--$5.3\%$ to $55.7$--$63.1\%$, ahead of sentence-level permutation training at $15.1$--$40.6\%$~\citep{guo2024spt}, while keeping forward recall. Replacing a reverse question's clues with another entity's shifts recall to $65.8$--$75.0\%$ on the new clue owner versus $0.0$--$0.8\%$ on the original, which rules out layout memorization.

We summarize our contributions below.
\begin{itemize}
\item \textbf{The block boundary curse.} Across three block diffusion models, reverse recall collapses once a fact crosses a block boundary.
\item \textbf{Three obstacles.} We trace standard and baseline failures to a missing cross-block reverse loss, a partial-mask shortcut, and a multi-hop entity echo verified by activation patching.
\item \textbf{\method{}.} Single-stream folded views keep native inference and lead all $18$ model--benchmark cells in reverse recall at the main seed.
\end{itemize}

\section{Background}
\label{sec:background}

\paragraph{Block diffusion.}
Given a prompt $c$, let $x=(x^0,\dots,x^{K-1})$ be a response of $n$ tokens split into $K$ blocks of $b$ tokens. Leaving $c$ implicit for brevity, a block diffusion model~\citep{arriola2025block} factorizes $p_\theta(x)=\prod_{k}p_\theta(x^k\mid x^{<k})$ and models each factor with masked diffusion. Write $x^k_t$ for block $k$ after each token is replaced by the mask token \texttt{[M]} independently with probability $t$. With loss weight $w(t)$, the training objective is
\begin{equation}
\mathcal{L}_{\mathrm{BD}}=\sum_{k=0}^{K-1}\mathbb{E}_{t,\,x^k_t}\Big[w(t)\!\!\sum_{i:\,x^k_{t,i}=\texttt{[M]}}\!\!-\log p_\theta\big(x^k_i\mid x^k_t,\,x^{<k}\big)\Big].
\label{eq:bd}
\end{equation}
To compute \cref{eq:bd} in one forward pass, modern block diffusion models concatenate the clean sequence $x$ and the noisy sequence $\tilde{x}$ into a $2n$-token two-stream input. A structured mask lets each clean block attend to itself and earlier clean blocks, and each noisy block attend bidirectionally within itself and to strictly earlier clean blocks. No block attends to a later block. Generation proceeds block by block and caches the keys and values of finished blocks.

\paragraph{Models.}
We study three block diffusion models with $b=32$. Fast-dLLM~v2 7B~\citep{wu2026fastdllmv2} is converted from Qwen2.5-7B-Instruct and uses shift-$1$ readout that predicts position $i$ at position $i-1$. SDAR-8B~\citep{cheng2025sdar}, with a Qwen3 backbone, and LLaDA2.0-mini~\citep{bie2025llada2}, a sparse mixture-of-experts model with 16B total and 1.4B active parameters, both read predictions in place.

\paragraph{Reversal curse.}
Full-sequence masked diffusion models show the reversal curse only weakly~\citep{nie2025llada,jeon2026theory}. \citet{chen2025dpad} note that block-wise generation may be exposed to it, without measuring the effect.

\section{Bidirectionality Ends at the Block Boundary}
\label{sec:phenomenon}

\subsection{Setup}
\label{sec:setup}
Following earlier knowledge-injection work~\citep{berglund2024reversal,pan2025masked}, we fine-tune a model on documents about fictional entities under an entity-agnostic prompt $c$ and question it in two directions. A \emph{forward} question gives an entity's name and asks for one attribute. A \emph{reverse} question gives two or three attribute \emph{clues} and asks for the name. Training uses LoRA~\citep{hu2022lora} with $240$ document views per entity, and evaluation runs each model's official greedy block decoder at $b=32$ for up to $64$ new tokens. We report ROUGE-1 \emph{word recall} of the gold answer~\citep{lin2004rouge} on document benchmarks and exact-containment \emph{accuracy} in single-sentence tests; see \cref{app:setup}.

\subsection{Same Block Versus Different Blocks}
\begin{table}[t]
\caption{\textbf{Same fact, two placements.} Accuracy (\%) on single-sentence facts after standard fine-tuning, with the name and the description in one block or in different blocks.}
\label{tab:placement}
\centering
\small
\begin{tabular}{lccc}
\toprule
 & \multicolumn{2}{c}{Reverse} & Forward \\
\cmidrule(lr){2-3}\cmidrule(lr){4-4}
Model & Same block & Different & Different \\
\midrule
Fast-dLLM v2 7B & 81.7 & 0.8 & 63.3 \\
SDAR-8B & 68.3 & 0.0 & 66.7 \\
LLaDA2.0-mini & 72.5 & 0.0 & 90.0 \\
\bottomrule
\end{tabular}
\end{table}

We begin with a test that isolates the block boundary. The data are single-sentence facts of the form \emph{name is description}, trained in one of two placements. In the \emph{same-block} placement the name and the description fall inside one block, whereas in the \emph{cross-block} placement neutral filler pushes the description into a later block.

\begin{figure}[t]
\centering
\includegraphics[width=\columnwidth]{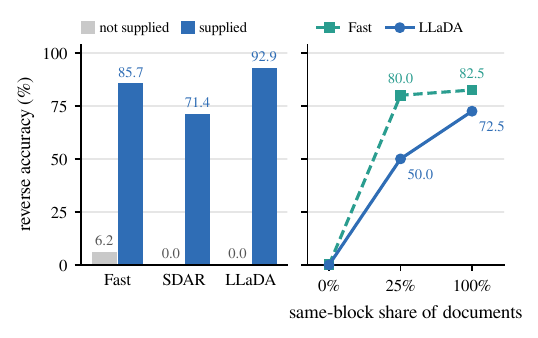}
\caption{\textbf{The missing reverse loss is the cause.} (Left) Within one run, reverse accuracy for facts with and without an added loss predicting earlier text from later text. (Right) Reverse accuracy of Fast-dLLM~v2 and LLaDA2.0-mini in a separate $40$-fact sweep over the share of each fact's training documents whose two ends share a block.}
\label{fig:closure}
\end{figure}

In \cref{tab:placement}, reverse accuracy falls from $68$--$82\%$ with both ends in one block to at most $0.8\%$ across blocks, while cross-block forward accuracy is $63$--$90\%$. The effect is also graded. As the share of each fact's training documents whose two ends share a block rises from $0\%$ to $25\%$ to $100\%$, reverse accuracy rises from $0\%$ to $50.0\%$ to $72.5\%$ on LLaDA2.0-mini and from $0\%$ to $80.0\%$ to $82.5\%$ on Fast-dLLM~v2 (\cref{fig:closure}, right). Changing the decoding order, decoding two blocks jointly, or finalizing one token at a time leaves the result unchanged, so the decoder is not responsible.

\subsection{Natural Documents}
In documents, cross-block placement is the default. To ensure that our benchmarks test it, we fixed two selection rules before testing any remedy. One inspects only the documents and requires the name and the clue to lie in different blocks for at least $60\%$ of name--clue pairs, with at least $50\%$ of clue sentences not repeating the name. The other inspects only standard fine-tuning of Fast-dLLM~v2 and requires at most $15\%$ reverse recall and at least a $20$-point forward--reverse gap.

Four datasets pass both rules; SDAR-8B and LLaDA2.0-mini play no role in selection yet show the same collapse. \textbf{Biography}~\citep{pan2025masked} describes fictional persons, each with an original document and four paraphrases, and names the person only in the first sentence. We train on one, three, or all five documents per person and call the settings \emph{Single}, \emph{Multi-3}, and \emph{Multi-5}. \textbf{LongBio}~\citep{yang2025longbio} has longer biographies of about $103$ tokens. \textbf{SynthLang}, our name for the public synthetic-language set of \citet{saito2025where}, lists five languages of each fictional person in a fixed order. \textbf{SW-Work}, the creative-work pages of SynthWorlds~\citep{gu2025synthworlds}, adds non-person entities and averages $9.7$ blocks per document. Counting the three Biography settings separately gives the six benchmarks in \cref{tab:main}.

After standard fine-tuning, Biography forward recall averages $82.9$--$95.1\%$ on the three models but reverse recall only $0.0$--$5.3\%$, and the first row of each group in \cref{tab:main} shows the same pattern on the other benchmarks. Qwen2.5-7B, the autoregressive parent of Fast-dLLM~v2, reaches $4.4\%$ reverse recall on the same data in \cref{tab:stdft}. On these document-scale facts, block diffusion with $32$-token blocks is no more bidirectional than its autoregressive parent.

\subsection{Why Standard Training and Fixes Fail}
\label{sec:why}

\begin{observation}
\label{obs:missing}
In \cref{eq:bd}, the block-$k$ loss depends on the input only through $x^k_t$ and $x^{<k}$. If an entity $A$ lies in block $j$ and a clue $B$ lies in block $k>j$, then no term of $\mathcal{L}_{\mathrm{BD}}$ predicts a masked token of $A$ given $B$.
\end{observation}

Standard training thus fits $p(B\mid A)$ and never $p(A\mid B)$. Within a block, random masking produces inputs with $A$ visible and $B$ masked as well as the converse, which is why same-block facts can be reversed.

\paragraph{Obstacle 1. No cross-block reverse loss.}
If the missing loss is the cause, adding it should restore reverse accuracy only for the facts that receive it. Within one training run, we split the facts into two groups. One group received additional views with later text as context and earlier text as target, while the other was trained as usual. Across Fast-dLLM~v2, SDAR-8B, and LLaDA2.0-mini, reverse accuracy reached $85.7\%$, $71.4\%$, and $92.9\%$ on the first group and stayed at $6.2\%$, $0\%$, and $0\%$ on the second (\cref{fig:closure}, left).

\paragraph{Obstacle 2. Reordering leaves a completion shortcut.}
Reordering fixes~\citep{golovneva2024reverse,guo2024spt} supply the missing loss by moving later text before the entity, but they keep the native noise, which usually masks the entity block only partly. On a $20$-person Biography development subset, we trained SDAR-8B with the clues placed before a \emph{partially} masked name block. Probed in the training format, this model filled in the name for $19$ of $20$ persons, yet it answered only $3$ of $20$ reverse questions, because it had learned to complete the name from fragments left visible in the block. Given only the first token of the name, it completed $15$, $17$, and $16$ of $20$ names with the person's own clues, no clues, and another person's clues. The shortcut resembles the Clever Hans cheat of teacher-forced training~\citep{bachmann2024pitfalls}, in which a revealed part of the answer makes the rest easy to fit. Masking the whole block leaves no fragment to complete and raised correct reverse answers from $3$ to $11$ of $20$.

\paragraph{Obstacle 3. Mask-based fixes leak the answer.}
The other family of fixes keeps the document in place and changes the attention mask so that earlier positions can see later text~\citep{lv2024bico}. In the $2n$-token two-stream pass of block diffusion, this lets a noisy early block $j$ also attend to clean later blocks $k>j$, which we call \emph{future-block attention}. In a multi-layer transformer, it leaks the target.

\begin{proposition}[Multi-hop entity-echo leakage]
\label{prop:echo}
Consider an $L$-layer two-stream block diffusion network on blocks $\{0,\dots,K-1\}$ in which each noisy block attends to noisy tokens only within itself. Write $a\to b$ when block $b$ attends to block $a$, so that arrows follow the flow of information, and let $h^{(d)}_j$ denote the layer-$d$ hidden states of noisy block $j$. Suppose the clean stream contains a path $j=u_0\to u_1\to\dots\to u_\ell=k$ with $\ell\ge 1$, and noisy block $j$ attends to clean block $k$. Then for every layer $d$ with $\ell+1\le d\le L$, the computation graph contains a path from the clean tokens $x^j$ to $h^{(d)}_j$.
\end{proposition}

Under block-causal clean attention, clean block $k$ attends to every clean block $j<k$, so letting noisy block $0$ attend to any clean block $k>0$ adds the edge $k\to\text{noisy }0$ and opens such a path with $\ell=1$. From layer $2$ on, the clean tokens $x^0$, which noisy block $0$ is trained to predict, reach $h^{(d)}_0$ through clean block $k$, as proved in \cref{app:proof}. Activation patching shows that a trained model reads this echo.

\paragraph{Evidence from activation patching.}
We test this on the $40$ Multi-3 reverse questions using models trained with future-block attention, which score only $1.7\%$ on SDAR-8B and $6.7\%$ on Fast-dLLM~v2 at test time. As detailed in \cref{app:patching} and \cref{fig:patching}, we patch top-third-layer activations from a name-prefixed source prompt sharing the question's clues and trailing \texttt{Answer:} span. With a replaced source name, patching only \texttt{Answer:} makes the future-block model output that name at $35.0\%$ and $88.3\%$ word recall on the two models, against $0.0\%$ and $11.7\%$ on the echo-free block-permutation control of \cref{sec:ablation}. Patching only true-name clues gives $21.7\%$ and $6.7\%$ on the future-block model and $0.0\%$ and $5.0\%$ on Standard FT, compared with $81.7\%$ and $84.2\%$ on the control. Future-block training thus routes the name through the clean copy, absent at test time.

\begin{figure*}[t]
\centering
\includegraphics[width=\textwidth]{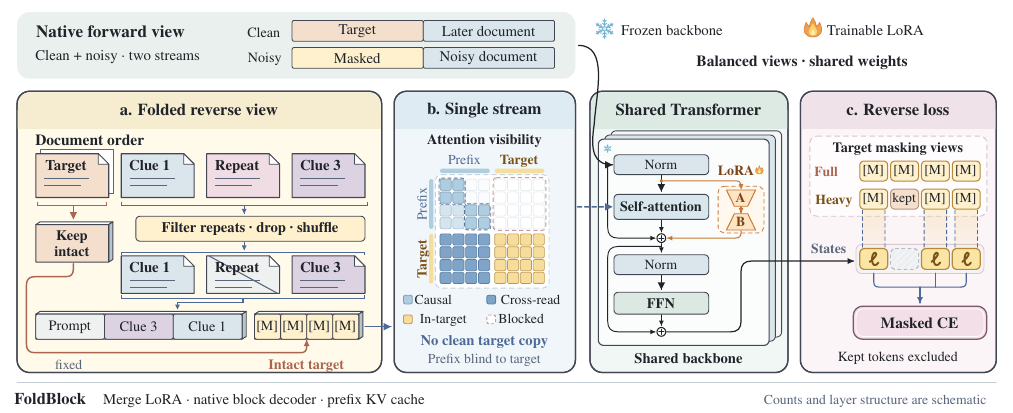}
\caption{\textbf{\method{} trains on two views and leaves inference unchanged.} Training mixes the unchanged document (forward view) with a single-stream folded reverse view without a clean copy. In the reverse view, subsampled, shuffled later clues form a clean block-causal prefix before a heavily masked target block $A$ ($50\%$ fully masked, $50\%$ $\mathrm{Beta}(3,1)$), and the loss covers only the masked tokens of $A$. Inference keeps the native mask, decoder, and prefix KV cache.}
\label{fig:method}
\end{figure*}

\section{\method{}}
\label{sec:method}

These obstacles point to four requirements for a remedy. It should supply the cross-block reverse loss, curb the partial-mask completion shortcut, avoid mask edits that open the entity echo of \cref{prop:echo}, and leave the architecture, inference mask, and prefix KV-cache decoding unchanged. \method{} meets all four by changing only the training views (\cref{fig:method}) under the same budget of $240$ views per entity, split equally between forward and reverse views.

\paragraph{Forward view.}
Half the views apply $\Lfwd$ via \cref{eq:bd} to the unchanged document to keep $p(\text{attributes}\mid\text{name})$.

\paragraph{Single-stream folded reverse view.}
The other half fold later sentences ahead of an earlier target block with no clean stream. From the document body after $c$, we slice a $b$-token \emph{target block} $A$ on its grid; we pick block~$0$ with probability $0.75$ or a uniform non-final block otherwise, discard earlier text, and split later text into sentence clues. Sentences repeating the entity's name or title verbatim are skipped whenever another clue remains (\cref{app:title}). Clue subsampling keeps each remaining clue with probability $0.65$, or at least two when available, and shuffles them into $B_{\mathrm{sub}}$.

We train on $[c;B_{\mathrm{sub}};A]$ in a single stream, which matches the block decoder's test-time input of a clean prefix plus one noisy block. For $A$ at $[p_{\mathrm{start}}, p_{\mathrm{end}})$, the clean prefix $[0, p_{\mathrm{start}})$ carries no loss, keeps block-causal attention, and cannot attend to $A$, while $A$ attends within itself and to the prefix. Every supervised position in $A$ holds \texttt{[M]} and Fast-dLLM~v2 predicts $A$'s first token at $p_{\mathrm{start}}-1$, so shift-$1$ readout never sees an unmasked target. Passing $[c;B_{\mathrm{sub}};A]$ through two streams~\citep{golovneva2024reverse,guo2024spt} doubles length and, when $p_{\mathrm{start}}$ is off the $32$-token grid, lets the noisy tail of $A$ read its clean head. With no clean copy, grid lines inside $A$ leak nothing, as verified in \cref{sec:ablation}, and keeping $A$ as one block avoids offset-dependent splits while cutting peak memory by $63\%$ and speeding training by $1.8$--$2.04\times$ (\cref{app:cost}).

Under $\mathrm{Beta}(3,1)$ token masking alone, an $m$-token span in $A$ is fully masked with probability $\frac{3}{m+3}$, or $33$--$43\%$ for $m\in[4,6]$. With probability $0.5$ we mask all of $A$ to match the all-\texttt{[M]} initial state of block decoding, and otherwise we mask each token independently with probability $r \sim \mathrm{Beta}(3,1)$ subject to $|M_r|\ge 1$. The loss averages cross-entropy over the masked positions $M_r$ of $A$,
\begin{equation}
\Lrev=\mathbb{E}_{M_r}\Big[\frac{1}{|M_r|}\sum_{i\in M_r}-\log p_\theta\big(A_i\mid A_r,B_{\mathrm{sub}},c\big)\Big],
\label{eq:rev}
\end{equation}
where $A_r$ is $A$ masked at $M_r$, with $r=1$ when fully masked. The fully masked half matters most for long targets such as multi-word titles; see \cref{app:mask_schedule}.

\begin{table*}[t]
\caption{\textbf{Main results.} \emph{Rev.}\ is reverse word recall and \emph{Avg.}\ the forward--reverse average (\%), with $40$ questions per direction. \emph{Bio avg.}\ averages the three Biography settings, and \emph{Overall} averages Bio avg., LongBio, SynthLang, and SW-Work. All methods use the native block-causal mask, the official decoder ($b=32$), and $240$ views per entity. Best value per column and model in bold. $^{*}$Standard fine-tuning forward recall on Fast-dLLM~v2 is below $50\%$.}
\label{tab:main}
\centering
\small
\setlength{\tabcolsep}{2.3pt}
\renewcommand{\arraystretch}{1.0}
\resizebox{\textwidth}{!}{%
\begin{tabular}{l*{14}{c}>{\columncolor{avgcol}}c>{\columncolor{avgcol}}c}
\toprule
 & \multicolumn{8}{c}{Biography} & & & & & & & & \\
\cmidrule(lr){2-9}
 & \multicolumn{2}{c}{Single} & \multicolumn{2}{c}{Multi-3} & \multicolumn{2}{c}{Multi-5} & \multicolumn{2}{c}{Bio avg.} & \multicolumn{2}{c}{LongBio$^{*}$} & \multicolumn{2}{c}{SynthLang} & \multicolumn{2}{c}{SW-Work$^{*}$} & \multicolumn{2}{>{\columncolor{avgcol}}c}{Overall} \\
\cmidrule(lr){2-3}\cmidrule(lr){4-5}\cmidrule(lr){6-7}\cmidrule(lr){8-9}\cmidrule(lr){10-11}\cmidrule(lr){12-13}\cmidrule(lr){14-15}\cmidrule(lr){16-17}
Method & Rev. & Avg. & Rev. & Avg. & Rev. & Avg. & Rev. & Avg. & Rev. & Avg. & Rev. & Avg. & Rev. & Avg. & Rev. & Avg. \\
\midrule
\rowcolor{grouphead}\multicolumn{17}{l}{\textbf{Fast-dLLM v2 7B}}\\
Standard FT & 5.0 & 40.2 & 5.8 & 47.3 & 5.0 & 44.8 & 5.3 & 44.1 & 5.8 & 24.6 & 1.2 & 31.9 & 9.0 & 24.8 & 5.3 & 31.3 \\
Larger train block (64) & 19.2 & 33.5 & 20.0 & 45.2 & 15.0 & 39.6 & 18.1 & 39.4 & 17.5 & 39.0 & 2.5 & 15.0 & 3.8 & 23.5 & 10.5 & 29.2 \\
FIM (PSM+SPM) & 50.8 & 67.7 & 40.8 & 60.8 & 37.5 & 57.8 & 43.0 & 62.1 & 27.5 & 45.0 & 3.8 & 38.8 & 7.9 & 36.1 & 20.6 & 45.5 \\
Reverse training & 19.2 & 47.4 & 23.3 & 53.7 & 6.7 & 46.3 & 16.4 & 49.1 & 7.5 & 25.7 & 6.9 & 34.1 & 9.2 & 32.7 & 10.0 & 35.4 \\
SPM & 68.3 & 75.4 & 53.3 & 63.2 & 50.0 & 65.5 & 57.2 & 68.0 & 32.5 & 46.2 & 22.5 & 46.9 & 13.8 & \textbf{36.5} & 31.5 & 49.4 \\
SPT & 67.5 & \textbf{79.6} & 64.2 & 76.5 & 55.8 & 70.8 & 62.5 & 75.6 & 63.3 & 55.8 & 25.0 & 55.0 & 11.7 & 31.5 & 40.6 & 54.5 \\
\rowcolor{oursbg} \textbf{\method{} (ours)} & \textbf{76.7} & 76.6 & \textbf{80.0} & \textbf{80.8} & \textbf{65.8} & \textbf{72.9} & \textbf{74.2} & \textbf{76.8} & \textbf{68.3} & \textbf{61.4} & \textbf{52.3} & \textbf{64.3} & \textbf{27.9} & 31.8 & \textbf{55.7} & \textbf{58.6} \\
\midrule
\rowcolor{grouphead}\multicolumn{17}{l}{\textbf{SDAR-8B}}\\
Standard FT & 5.0 & 42.3 & 0.8 & 44.6 & 2.5 & 48.0 & 2.8 & 45.0 & 1.7 & 30.9 & 0.0 & 27.5 & 4.0 & 29.2 & 2.1 & 33.1 \\
Larger train block (64) & 18.3 & 28.7 & 24.2 & 49.9 & 31.7 & 48.9 & 24.7 & 42.5 & 2.5 & 26.7 & 14.4 & 34.7 & 6.9 & 25.1 & 12.1 & 32.2 \\
FIM (PSM+SPM) & 13.3 & 56.0 & 23.3 & 61.0 & 9.2 & 53.5 & 15.3 & 56.8 & 10.0 & 41.5 & 6.2 & 35.6 & 5.6 & 25.3 & 9.3 & 39.8 \\
Reverse training & 15.0 & 49.2 & 25.8 & 56.4 & 21.7 & 57.3 & 20.8 & 54.3 & 18.3 & 40.9 & 26.5 & 33.2 & 4.2 & 30.9 & 17.5 & 39.8 \\
SPM & 50.0 & 71.9 & 57.5 & 78.8 & 46.7 & 73.3 & 51.4 & 74.7 & 26.7 & 46.9 & 11.7 & 45.8 & 10.0 & 30.0 & 24.9 & 49.3 \\
SPT & 52.5 & 73.3 & 60.0 & 78.8 & 57.5 & 77.9 & 56.7 & 76.7 & 60.8 & 62.3 & 20.0 & 56.2 & 4.4 & 29.7 & 35.5 & 56.2 \\
\rowcolor{oursbg} \textbf{\method{} (ours)} & \textbf{72.5} & \textbf{75.5} & \textbf{69.2} & \textbf{79.1} & \textbf{77.5} & \textbf{85.5} & \textbf{73.1} & \textbf{80.0} & \textbf{91.7} & \textbf{73.3} & \textbf{58.5} & \textbf{57.4} & \textbf{29.0} & \textbf{42.4} & \textbf{63.1} & \textbf{63.3} \\
\midrule
\rowcolor{grouphead}\multicolumn{17}{l}{\textbf{LLaDA2.0-mini}}\\
Standard FT & 0.0 & 45.6 & 0.0 & 49.0 & 0.0 & 48.1 & 0.0 & 47.6 & 0.8 & 36.7 & 1.2 & 43.1 & 1.2 & 28.2 & 0.8 & 38.9 \\
Larger train block (64) & 12.5 & 41.4 & 11.7 & 44.3 & 8.3 & 40.9 & 10.8 & 42.2 & 4.2 & 42.1 & 7.5 & 27.5 & 2.5 & 27.6 & 6.3 & 34.9 \\
FIM (PSM+SPM) & 8.3 & 53.7 & 4.2 & 52.1 & 4.2 & 52.1 & 5.6 & 52.6 & 0.0 & 47.5 & 1.2 & 45.6 & 6.0 & 39.7 & 3.2 & 46.4 \\
Reverse training & 11.7 & 50.1 & 30.8 & 62.9 & 40.8 & 67.4 & 27.8 & 60.1 & 1.7 & 43.3 & 19.4 & 48.4 & 3.3 & 34.0 & 13.0 & 46.5 \\
SPM & 25.8 & 62.9 & 4.2 & 52.1 & 20.8 & 59.2 & 16.9 & 58.1 & 9.2 & 45.8 & 2.5 & 31.9 & 3.5 & 38.0 & 8.0 & 43.4 \\
SPT & 45.8 & \textbf{70.4} & 49.2 & 74.0 & 50.8 & 74.2 & 48.6 & 72.9 & 5.0 & 49.4 & 3.8 & 48.1 & 2.9 & 37.8 & 15.1 & 52.0 \\
\rowcolor{oursbg} \textbf{\method{} (ours)} & \textbf{54.2} & 69.0 & \textbf{66.7} & \textbf{81.5} & \textbf{64.2} & \textbf{79.6} & \textbf{61.7} & \textbf{76.7} & \textbf{79.2} & \textbf{83.5} & \textbf{57.7} & \textbf{71.4} & \textbf{24.4} & \textbf{44.4} & \textbf{55.8} & \textbf{69.0} \\
\bottomrule
\end{tabular}}
\end{table*}

\begin{figure*}[t]
\centering
\includegraphics[width=\textwidth]{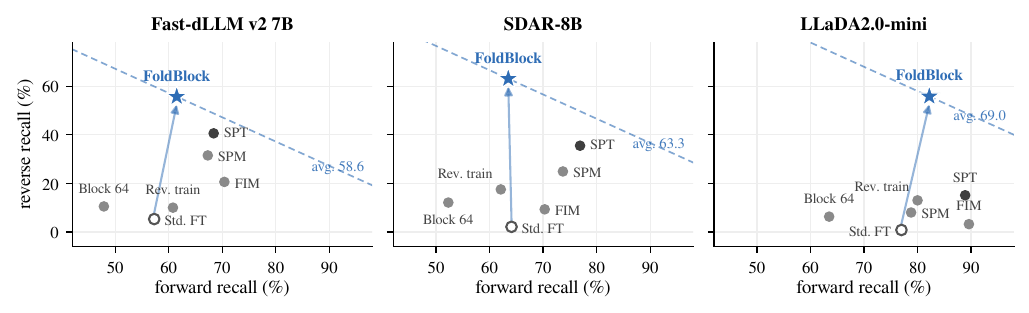}
\caption{\textbf{Forward--reverse trade-off.} Overall forward and reverse recall of each method in \cref{tab:main}. The arrow runs from standard fine-tuning to \method{}, and the dashed line marks all points with the same forward--reverse average as \method{}. \emph{Block 64} is the larger training block and \emph{Rev.\ train} is word-level reverse training.}
\label{fig:tradeoff}
\end{figure*}

\paragraph{Objective and deployment.}
Each update optimizes $\mathcal{L}=\tfrac{1}{2}\Lfwd+\tfrac{1}{2}\Lrev$ over LoRA weights, following \cref{alg:bb}. Folding is training-only; merging adds no parameters, and closed-book QA runs the official decoder at $b=32$ with prefix KV caching.

\section{Experiments}
\label{sec:exp}

\subsection{Setup}
\paragraph{Protocol.}
Each benchmark setting trains on $40$ entities in one run with $240$ views per entity, identical LoRA modules, learning rate $2\times 10^{-4}$, and seed $3407$, as detailed in \cref{app:setup}. We evaluate $40$ forward and $40$ reverse questions with each model's official greedy block decoder and report reverse recall and the forward--reverse average, alongside forward recall and $95\%$ bootstrap intervals in \cref{app:fwd,tab:ci}. Because a single-cell $95\%$ interval spans about $\pm 10$ points, we emphasize averages across benchmarks.

\paragraph{Baselines.}
All baselines keep the native block-causal mask and the official decoder; see \cref{app:baselines}. They are standard fine-tuning, denoted \emph{Standard FT}, a $b=64$ training block decoded at $b=32$, reverse training~\citep{golovneva2024reverse}, PSM+SPM FIM and suffix-first SPM~\citep{bavarian2022fim}, and sentence-permutation SPT~\citep{guo2024spt}. Two published fixes built for other architectures stay near standard fine-tuning on block diffusion models and are left out of \cref{tab:main}. As reported in \cref{app:outside}, an adaptation of DiffER~\citep{he2026differ} for full-sequence diffusion reaches at most $0.8\%$ reverse recall on Biography, and BICO~\citep{lv2024bico} for autoregressive models at most $10.0\%$.

\subsection{Main Results}
\paragraph{Reverse recall across models.}
\Cref{tab:main} compares all seven native-mask methods on the three backbones and six benchmarks. In overall reverse recall, standard fine-tuning stays at $0.8$--$5.3\%$; a larger block, FIM, and word-level reversal reach $3$--$21\%$, suffix-first SPM $8$--$32\%$, and SPT \mbox{$15$--$41\%$}. \method{} reaches $55.7$--$63.1\%$ and leads all $18$ cells in reverse recall at the main seed. Across nine three-seed cells, its mean reverse recall exceeds SPT's by \mbox{$6.4$--$32.6$} points in eight cells and ties on Fast-dLLM~v2 Single (\cref{app:seeds}). On SDAR-8B it also leads the forward--reverse average on all six benchmarks. On Biography, Fast-dLLM~v2 with \method{} also beats Qwen2.5-7B with SPT in reverse recall at $74.2\%$ versus $53.3\%$; see \cref{app:ar}.

\paragraph{Forward--reverse trade-off.}
In \cref{fig:tradeoff}, \method{} moves every model almost straight up from standard fine-tuning. Overall reverse recall rises by $50$--$61$ points while forward recall shifts by only $-0.7$ to $+5.3$ points and stays close to standard fine-tuning on every backbone. By contrast, span- and sentence-reordering baselines such as SPM and SPT raise forward and reverse recall together, and SPT, the strongest of them, gains $11$--$13$ forward points but reaches only $15$--$41\%$ reverse recall. Among the native-mask methods of \cref{tab:main}, \method{} achieves the highest forward--reverse average on all three models, even though its forward recall trails that of SPT and FIM. On Fast-dLLM~v2, its three-seed mean average reaches $59.9\pm2.9\%$ versus $56.8\pm3.2\%$ for SPT and leads on two of three seeds.

\paragraph{Where the margin is largest.}
The gap over reordering baselines widens on LongBio and SynthLang and on the sparse mixture-of-experts model. For instance, on LLaDA2.0-mini, SPT falls to $5.0\%$ on LongBio and $3.8\%$ on SynthLang, whereas \method{} reaches $79.2\%$ and $57.7\%$. Gains also hold when no clue sits next to the name block. On SDAR-8B LongBio, \method{} reaches $93.3\%$ on the $15$ questions whose nearest clue is two blocks away, while standard fine-tuning stays near zero at every distance in \cref{app:distance}.

\subsection{Ablations and Block-Permutation Masking}
\label{sec:ablation}

\begin{table}[t]
\caption{\textbf{Ablations of \method{}.} Each row changes one design choice under the protocol of \cref{tab:main}. Cells show forward\,/\,reverse word recall (\%). \emph{Target split at the block grid} applies the native $32$-token block-causal mask to the single-stream sequence, which splits the target when prefix length is not a multiple of $32$.}
\label{tab:ablation}
\centering
\small
\setlength{\tabcolsep}{3pt}\renewcommand{\arraystretch}{1.2}
\resizebox{\columnwidth}{!}{%
\begin{tabular}{lcccc}
\toprule
 & \multicolumn{2}{c}{Fast, Multi-3} & \multicolumn{2}{c}{SDAR, LongBio} \\
\cmidrule(lr){2-3}\cmidrule(lr){4-5}
Variant & Fwd. & Rev. & Fwd. & Rev. \\
\midrule
\rowcolor{oursbg} \quad\textbf{\method{}} & 81.6 & 80.0 & 55.0 & 91.7 \\
\midrule
\multicolumn{5}{l}{\textit{Views and clues}} \\
\quad No forward view & 14.3 & 68.3 & 7.7 & 95.8 \\
\quad Clues in original order, no subsampling & 81.5 & 65.8 & 55.0 & 44.2 \\
\quad No clue subsampling & 82.1 & 67.5 & 53.1 & 47.5 \\
\multicolumn{5}{l}{\textit{Target block}} \\
\quad Uniform target block & 83.1 & 80.8 & 40.8 & 69.2 \\
\quad Target split at the block grid & 86.6 & 79.2 & 59.6 & 97.5 \\
\multicolumn{5}{l}{\textit{Target masking}} \\
\quad Mask rate $\sim U(0,1)$ & 84.2 & 73.3 & 56.6 & 55.0 \\
\quad No fully masked half & 86.2 & 80.0 & 43.1 & 90.0 \\
\bottomrule
\end{tabular}}
\end{table}

\paragraph{Design choices.}
\Cref{tab:ablation} ablates \method{} on Fast-dLLM~v2 Multi-3 and SDAR-8B LongBio. Removing the forward view collapses forward recall on both settings to $14.3\%$ and $7.7\%$. Keeping all clues in their original order without subsampling lowers reverse recall to $65.8\%$ and $44.2\%$. Turning off clue subsampling alone lowers it to $67.5\%$ and $47.5\%$, so subsampling rather than shuffling accounts for most of that drop. Sampling the target block uniformly leaves Multi-3 nearly unchanged at $80.8\%$ versus $80.0\%$ but lowers SDAR-8B LongBio reverse recall from $91.7\%$ to $69.2\%$ and forward recall to $40.8\%$. Replacing heavy target masking with $U(0,1)$ masking, which directly tests Obstacle~2, lowers reverse recall to $73.3\%$ and $55.0\%$. On SDAR-8B LongBio, the forward drop without the forward view and all four reverse drops above have $95\%$ paired bootstrap intervals excluding zero. Splitting the target at the $32$-token grid reaches $79.2\%$ and $97.5\%$ without hurting, because grid splits leak nothing without a clean stream; one-block $A$ is a mask simplification, not the source of gain. Removing the fully masked half raises the average by $2.3$--$6.9$ points on Biography and Fast-dLLM~v2 LongBio, but lowers SDAR-8B LongBio by $6.7$ points and SW-Work reverse recall by $6.9$ and $10.5$ points; see \cref{app:mask_schedule}.

\paragraph{Folded views versus block-permutation masking.}
Once echoes are removed, one could also keep the document in place and change only the attention mask. We compare with such an XLNet-style alternative~\citep{yang2019xlnet}, \emph{block-permutation masking}, which samples a block order and restricts attention to it (\cref{app:inplace}). It is competitive on Biography but trails \method{} on LongBio at $60.0\%$ versus $91.7\%$ on SDAR-8B and $38.3\%$ versus $79.2\%$ on LLaDA2.0-mini, and overall on LLaDA2.0-mini at $40.6\%$ versus $55.8\%$, as reported in \cref{tab:v2cmp}. On Fast-dLLM~v2 it has the higher forward--reverse average at $63.1\%$ versus $58.6\%$, while \method{} has the higher reverse recall at $55.7\%$ versus $52.9\%$. On LongBio, when clues span all later blocks, block~$0$ sees all of them only if sampled last with probability $1/K$, whereas \method{} targets block~$0$ in $75\%$ of reverse views.

\begin{figure}[t]
\centering
\includegraphics[width=\columnwidth]{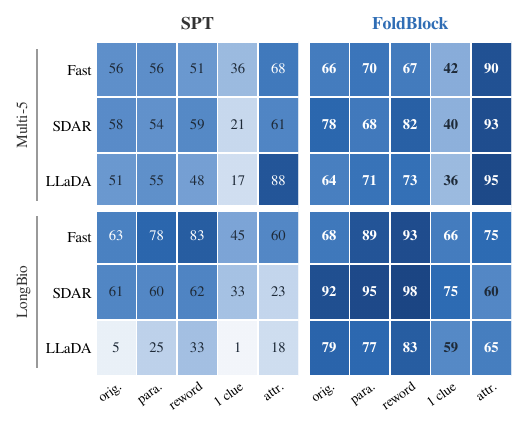}
\caption{\textbf{Reverse recall (\%) under changed questions.} \emph{para.} averages three rephrasings, \emph{reword} rewords the clue predicates, \emph{1 clue} keeps one clue, and \emph{attr.} asks for an earlier-block attribute from a later-block one. \method{} leads SPT and Standard FT in all $30$ cells, and standard fine-tuning stays below $15\%$ (\cref{tab:robust}).}
\label{fig:robust}
\end{figure}

\subsection{Does the Model Use the Clues?}
\label{sec:robust}

Placing clues ahead of the target block could still let a model exploit prompt layout or a memorized entity prior rather than the clues. Two tests verify that \method{} retrieves the entity from the content of the clues.

\paragraph{Clue swap.}
Replacing each reverse question's clues with another person's gives \method{} $67.5\%$, $75.0\%$, and $65.8\%$ recall on the new clue owner across Fast-dLLM~v2, SDAR-8B, and LLaDA2.0-mini, close to $65.8\%$, $77.5\%$, and $64.2\%$ on own clues; see \cref{tab:swap}. Original-person recall is \mbox{$0.0$--$0.8\%$}, and no-clue recall is $0.0$--$2.5\%$.

\paragraph{Changed questions.}
\method{} stays above SPT under every change to the phrasing or structure of the questions in \cref{fig:robust,tab:robust}. Even a single clue yields \mbox{$35.8$--$75.0\%$}, and cross-block attribute queries reach \mbox{$60.0$--$95.0\%$}, against $0.0$--$13.3\%$ for standard fine-tuning.

\subsection{Representations, Cost, and General Capability}
\label{sec:further}

\paragraph{Where cross-view alignment emerges.}
Layer-wise probes in \cref{app:repr} show that cross-view alignment of the name block stays near zero through the lower two thirds of the network and appears only in the top layers, where \method{} peaks at $0.28$ versus $0.20$ for SPT on Fast-dLLM~v2 and $0.37$ versus $0.15$ on SDAR-8B. Forward and reverse states thus align in the upper layers from echo-free token denoising alone, without an auxiliary alignment loss.

\paragraph{Cost and general capability.}
Toggling the prefix KV cache leaves scores unchanged on $80/80$ SDAR-8B and $77/80$ Fast-dLLM~v2 questions in \cref{app:cost}. On GSM8K and SciQ across both dense models, \method{} stays within $3$ points of standard fine-tuning or above it. Free-form RACE-H drops on SDAR-8B as answers drift into prose, whereas constrained A/B/C/D decoding in \cref{app:general} recovers $86.0\%$ versus $85.5\%$ on the base model.

\section{Related Work}
\label{sec:related}
\paragraph{Diffusion language models.} Discrete diffusion models generate by iterative unmasking~\citep{austin2021d3pm,lou2024sedd,sahoo2024mdlm} and scale to global-attention language models~\citep{nie2025llada,ye2025dream}. Block diffusion~\citep{arriola2025block} restores prefix KV caching~\citep{wu2026fastdllmv2,cheng2025sdar,bie2025llada2}, and recent work improves inference speed or editing at block boundaries~\citep{sun2025blockwise,chen2025dpad,mou2026mbe,mann2026b3}. Our focus is how block-causal training stores knowledge in the weights.

\paragraph{The reversal curse.} The reversal curse in autoregressive models~\citep{berglund2024reversal,allenzhu2024physics,kitouni2024factorization,zhu2024theory,wang2025binding} has motivated reordering~\citep{golovneva2024reverse,guo2024spt}, mask edits~\citep{lv2024bico,yang2019xlnet}, prompt demasking~\citep{pan2025masked}, and data recipes such as the identity bridge~\citep{ma2026identitybridge}. Permutation training~\citep{guo2024spt} and FIM~\citep{bavarian2022fim} move later text forward without block-aligned, heavily masked targets.

\paragraph{Bidirectionality.} Analyses of full-sequence diffusion models~\citep{jeon2026theory,he2026differ} assume global attention. \citet{codaforno2026illusion} find that masking-based objectives reverse a fact only when the source entity is a prediction target, consistent with Obstacle~1 and our patching.

\section{Conclusion}
\label{sec:conclusion}
Block diffusion is bidirectional inside a block and causal across blocks, and reverse recall follows the same boundary. Under standard fine-tuning, $32$-token block diffusion matches its autoregressive parent on Biography and stays at $0$--$9\%$ reverse recall across all six benchmarks. We trace this to a missing cross-block reverse loss, while existing fixes hit a partial-mask completion shortcut or multi-hop entity echoes. \method{} addresses all three with single-stream folded views in the clean-prefix, noisy-block format of block decoding. At the main seed it leads all $18$ model--benchmark cells in reverse recall, adds no parameters, and keeps the native mask, decoder, and prefix KV cache. Dropping the clean stream also removes the clean copy that a grid split could expose and cuts peak training memory by $63\%$ relative to two-stream folding. Training-only view folding restores bidirectional fact recall without giving up block-causal caching. \textbf{Limitations.} Each benchmark covers $40$ entities, so single-cell intervals are wide, and nine of the $18$ main cells use one seed. Near-duplicate attributes keep SW-Work hard for all methods, as analyzed in \cref{app:errors}, and \method{} filters name-repeating clues whereas baselines do not. On SDAR-8B LongBio, forward recall is $55.0\%$, below $60.1\%$ under standard fine-tuning.

\raggedbottom
\newpage
\section*{Impact Statement}
This paper studies how block diffusion language models store and retrieve facts and proposes a fine-tuning method that improves reverse recall. All experiments use fictional entities. Easier reverse retrieval applies to any fact in the fine-tuning data, including personal information, so the usual care in curating such data carries over.

\bibliography{references}
\bibliographystyle{icml2027}

\newpage
\appendix
\crefalias{section}{appendix}
\crefalias{subsection}{appendix}
\onecolumn
\raggedbottom

\section{Experimental Details}
\label{app:setup}

\paragraph{Models.}
Fast-dLLM~v2 7B~\citep{wu2026fastdllmv2} is converted from Qwen2.5-7B-Instruct~\citep{qwen25} and reads the prediction for position $i$ at position $i-1$. SDAR-8B-Chat~\citep{cheng2025sdar} uses a Qwen3 backbone and reads predictions in place, and we use its released $b=32$ checkpoint. LLaDA2.0-mini~\citep{bie2025llada2} is a sparse mixture-of-experts model with $256$ experts, 16B total and 1.4B active parameters, and also reads in place. All three are evaluated with their official block decoders at $b=32$, greedy selection, and a limit of $64$ new tokens.

\paragraph{Training.}
All methods fine-tune LoRA adapters with identical rank and target modules within each model. For LLaDA2.0-mini, the adapters cover attention and the frequently routed experts. Cycling through each entity's document pool ($1$, $3$, or up to $5$ documents), every entity receives $240$ training views ($120$ forward--reverse pairs for \method{}), giving $1200$ steps of $8$ sequences across $40$ entities. The main seed is $3407$, with three-seed reruns in \cref{app:seeds}, and the learning rate is $2\times 10^{-4}$ for all three models and all cells. Evaluation uses the final checkpoint. All \method{} runs share one configuration across models and benchmarks, and \cref{alg:bb} summarizes one training step.

\begin{algorithm}[H]
\caption{One \method{} Training Step}
\label{alg:bb}
\begin{algorithmic}[1]
\STATE \textbf{Input:} entity-agnostic prompt $c$, document $d$, block size $b$ ($4$ fwd--rev pairs/step)
\STATE $\Lfwd \leftarrow$ native two-stream block diffusion loss (\cref{eq:bd}) on $(c, d)$
\STATE slice target block $A$ on $b$-token grid of $d$ (block $0$ w.p.\ $0.75$, else non-final block; drop text before $A$)
\STATE skip name-repeating clues when others remain; subsample clues (keep $0.65$, $\ge 2$) and shuffle into $B_{\mathrm{sub}}$
\STATE assemble single-stream input $y \leftarrow [c;\,B_{\mathrm{sub}};\,A]$ with clean prefix $[c;\,B_{\mathrm{sub}}]$ blind to $A$
\STATE mask all of $A$ w.p.\ $0.5$, else each token w.p.\ $r \sim \mathrm{Beta}(3,1)$ ($|M_r|\ge 1$)
\STATE $\Lrev \leftarrow$ masked cross-entropy on $A$ (\cref{eq:rev})
\STATE update LoRA parameters with $\tfrac{1}{2}\Lfwd+\tfrac{1}{2}\Lrev$
\end{algorithmic}
\end{algorithm}

\paragraph{Benchmarks and questions.}
For every benchmark we sample $40$ entities. Forward questions give the entity name and ask for one attribute. Reverse questions give two or three attributes and ask for the name. The clues are chosen from text outside the block that contains the name, and the answer is unique among the $40$ entities. Block boundaries depend on each model's tokenizer and chat template, so for a given model a few queried clues still share the name's block (the $d=0$ bins of \cref{tab:distance}). Attribute values appear verbatim in the training documents. Benchmarks with one source document per entity add up to four order-preserving DeepSeek-V4.1-Flash paraphrases (outside all three tested model families) that pass exact string matching on the entity name and all queried attributes, giving $200$ documents on LongBio, $137$ on SynthLang, and $66$ on SW-Work. Biography uses its five official documents. SynthLang uses the file \texttt{synth\_language5.jsonl} from the public release of \citet{saito2025where}, which covers $3{,}000$ persons. The controlled test of \cref{sec:phenomenon} uses single-sentence name--description facts following \citet{berglund2024reversal}. In the cross-block placement, neutral filler moves the description to a later block, and accuracy is measured by exact containment.

\paragraph{Benchmark selection.}
Rule 1 inspects only the documents across all three tokenizers and requires at least $60\%$ of name--clue pairs to lie in different $32$-token blocks and at least $50\%$ of clue sentences not to repeat the entity name. Rule 2 inspects only Fast-dLLM~v2 Standard FT and requires reverse recall at most $15\%$ with a forward--reverse gap of at least $20$ points; SDAR-8B and LLaDA2.0-mini play no role in selection. Candidates failing either rule, such as unfilled single-sentence sets or passages repeating the name, are excluded from \cref{tab:main}, and benchmarks below $50\%$ Fast-dLLM~v2 forward recall carry~$^{*}$.

\paragraph{Decoding is not the cause.}
In the cross-block test, altering block order, unmasking one token per step, or decoding two blocks jointly leaves reverse accuracy unchanged, regardless of where the name sits in its block.

\paragraph{Confidence intervals.}
All intervals are $95\%$ percentile bootstrap intervals over questions with $5000$ resamples.

\section{Baselines and Autoregressive Reference}
\label{app:baselines}
All baselines in \cref{tab:main} keep the native block-causal mask at training and inference and receive $240$ views per entity. The larger training block is trained at $b=64$ and decoded at $b=32$. Reverse training replaces one view in three with a word-level reversal that preserves entity names~\citep{golovneva2024reverse}. FIM (PSM+SPM) and SPM split each document into prefix, middle, and suffix~\citep{bavarian2022fim}, with native FIM tokens on the Qwen-based models and plain-text sentinels on LLaDA2.0-mini. SPT presents semantic units in original, reversed, or randomly permuted order with equal probability~\citep{guo2024spt}.

\subsection{Published Fixes Outside the Main Table}
\label{app:outside}
Two published fixes for the reversal curse were built for other architectures, and both stay close to standard fine-tuning on block diffusion models (\cref{tab:outside}). \textbf{DiffER}~\citep{he2026differ} targets full-sequence diffusion models. It masks whole entities, so that a name is either fully masked or fully visible, adds reversed statements for a subset of the training facts, and adds inverse-relation data. We apply whole-entity masking on top of the native block diffusion noise and train with the same budget as all other methods. We draw the reversed statements only from entities outside the test set, since reversed statements about test entities would contain the answers. We also leave out the inverse-relation data, which predicts a relation word and has no counterpart in questions that ask for a name. DiffER reaches at most $0.8\%$ reverse recall on Biography. \textbf{BICO}~\citep{lv2024bico} targets autoregressive models. It trains with bidirectional attention over the whole response, predicts tokens masked with probability $0.15$, and uses the native objective in a quarter of the views, with inference run on the official block decoder. Its reverse recall stays within $6$ points of standard fine-tuning in every Biography setting. BICO serves as our instance of full-sequence bidirectional training~\citep{kitouni2024factorization}; because it departs from the block-causal mask during training, we report it here rather than in \cref{tab:main}.

\begin{table}[t]
\caption{\textbf{Standard fine-tuning on Biography.} Forward and reverse word recall (\%) averaged over the three Biography settings ($\mathrm{lr}=2\times 10^{-4}$). Qwen2.5-7B is the autoregressive parent of Fast-dLLM~v2.}
\label{tab:stdft}
\centering
\small
\begin{tabular}{llcc}
\toprule
Model & Type & Forward & Reverse \\
\midrule
Qwen2.5-7B & Autoregressive & 63.1 & 4.4 \\
Fast-dLLM v2 7B & Block diffusion & 82.9 & 5.3 \\
SDAR-8B & Block diffusion & 87.2 & 2.8 \\
LLaDA2.0-mini & Block diffusion & 95.1 & 0.0 \\
\bottomrule
\end{tabular}
\end{table}

\begin{table}[H]
\caption{\textbf{DiffER and BICO on Biography}, compared with standard fine-tuning and \method{}. Cells show forward\,/\,reverse word recall (\%) under the evaluation protocol of \cref{tab:main}.}
\label{tab:outside}
\centering
\small
\begin{tabular}{llccc}
\toprule
Model & Method & Single & Multi-3 & Multi-5 \\
\midrule
\multirow{4}{*}{Fast-dLLM v2 7B} & Standard FT & 75.4\,/\,5.0 & 88.8\,/\,5.8 & 84.6\,/\,5.0 \\
 & DiffER & 83.1\,/\,0.0 & 88.5\,/\,0.0 & 85.4\,/\,0.0 \\
 & BICO & 59.4\,/\,8.3 & 61.3\,/\,7.5 & 69.0\,/\,10.0 \\
 & \cellcolor{oursbg}\textbf{\method{} (ours)} & \cellcolor{oursbg}76.5\,/\,\textbf{76.7} & \cellcolor{oursbg}81.6\,/\,\textbf{80.0} & \cellcolor{oursbg}80.0\,/\,\textbf{65.8} \\
\midrule
\multirow{4}{*}{SDAR-8B} & Standard FT & 79.6\,/\,5.0 & 88.4\,/\,0.8 & 93.5\,/\,2.5 \\
 & DiffER & 88.5\,/\,0.0 & 90.7\,/\,0.8 & 88.4\,/\,0.0 \\
 & BICO & 76.7\,/\,1.7 & 93.3\,/\,6.7 & 86.0\,/\,2.5 \\
 & \cellcolor{oursbg}\textbf{\method{} (ours)} & \cellcolor{oursbg}78.4\,/\,\textbf{72.5} & \cellcolor{oursbg}89.0\,/\,\textbf{69.2} & \cellcolor{oursbg}93.5\,/\,\textbf{77.5} \\
\bottomrule
\end{tabular}
\end{table}

\subsection{Autoregressive Reference}
\label{app:ar}

\Cref{tab:stdft} summarizes standard fine-tuning on Biography for the three block diffusion models and Qwen2.5-7B-Instruct, the autoregressive parent of Fast-dLLM~v2, and \cref{tab:ar} gives the per-setting results. Standard fine-tuning gives nearly the same reverse recall of $4.4\%$ and $5.3\%$ in the two architectures. SPT reaches $53.3\%$ in its native autoregressive setting, while \method{} on Fast-dLLM~v2 reaches $74.2\%$.

\begin{table}[H]
\caption{\textbf{Autoregressive reference on Biography.} Forward\,/\,reverse\,/\,average word recall (\%).}
\label{tab:ar}
\centering
\small
\setlength{\tabcolsep}{3.5pt}
\begin{tabular}{llcccc}
\toprule
Model & Method & Single & Multi-3 & Multi-5 & Bio avg.\ (rev.\,/\,avg.) \\
\midrule
Qwen2.5-7B (autoregressive) & Standard FT & 28.8\,/\,5.0\,/\,16.9 & 75.6\,/\,5.0\,/\,40.3 & 85.0\,/\,3.3\,/\,44.2 & 4.4\,/\,33.8 \\
Qwen2.5-7B (autoregressive) & SPT & 34.4\,/\,30.8\,/\,32.6 & 96.7\,/\,69.2\,/\,82.9 & 85.8\,/\,60.0\,/\,72.9 & 53.3\,/\,62.8 \\
Fast-dLLM v2 7B (block diffusion) & Standard FT & 75.4\,/\,5.0\,/\,40.2 & 88.8\,/\,5.8\,/\,47.3 & 84.6\,/\,5.0\,/\,44.8 & 5.3\,/\,44.1 \\
\rowcolor{oursbg} Fast-dLLM v2 7B (block diffusion) & \textbf{\method{} (ours)} & 76.5\,/\,76.7\,/\,76.6 & 81.6\,/\,80.0\,/\,80.8 & 80.0\,/\,65.8\,/\,72.9 & 74.2\,/\,76.8 \\
\bottomrule
\end{tabular}
\end{table}

\section{Supplementary Results for the Main Table}
\label{app:fwd}

\subsection{Forward Recall}
\Cref{tab:fwd} reports forward word recall for every cell of \cref{tab:main}.

\begin{table}[H]
\caption{\textbf{Forward word recall (\%)} for all cells of \cref{tab:main}.}
\label{tab:fwd}
\centering
\small
\begin{tabular}{lcccccc}
\toprule
Method & Single & Multi-3 & Multi-5 & LongBio & SynthLang & SW-Work \\
\midrule
\multicolumn{7}{l}{\textit{Fast-dLLM v2 7B}}\\[1pt]
Standard FT & 75.4 & 88.8 & 84.6 & 43.4 & 62.6 & 40.6\\
Larger train block (64) & 47.8 & 70.4 & 64.2 & 60.5 & 27.5 & 43.2\\
FIM (PSM+SPM) & 84.6 & 80.8 & 78.1 & 62.5 & 73.8 & 64.3\\
Reverse training & 75.6 & 84.1 & 85.9 & 43.9 & 61.3 & 56.2\\
SPM & 82.5 & 73.1 & 81.0 & 59.9 & 71.3 & 59.2\\
SPT & 91.7 & 88.8 & 85.8 & 48.3 & 85.0 & 51.3\\
\rowcolor{oursbg} \textbf{\method{} (ours)} & 76.5 & 81.6 & 80.0 & 54.4 & 76.2 & 35.6\\
\midrule
\multicolumn{7}{l}{\textit{SDAR-8B}}\\[1pt]
Standard FT & 79.6 & 88.4 & 93.5 & 60.1 & 55.0 & 54.4\\
Larger train block (64) & 39.1 & 75.6 & 66.1 & 50.9 & 55.0 & 43.3\\
FIM (PSM+SPM) & 98.7 & 98.7 & 97.8 & 73.0 & 65.0 & 45.0\\
Reverse training & 83.4 & 87.0 & 92.9 & 63.5 & 39.9 & 57.6\\
SPM & 93.8 & 100.0 & 99.9 & 67.1 & 79.9 & 50.0\\
SPT & 94.1 & 97.6 & 98.3 & 63.8 & 92.4 & 55.0\\
\rowcolor{oursbg} \textbf{\method{} (ours)} & 78.4 & 89.0 & 93.5 & 55.0 & 56.2 & 55.8\\
\midrule
\multicolumn{7}{l}{\textit{LLaDA2.0-mini}}\\[1pt]
Standard FT & 91.3 & 97.9 & 96.2 & 72.5 & 85.0 & 55.2\\
Larger train block (64) & 70.3 & 76.9 & 73.5 & 80.0 & 47.5 & 52.7\\
FIM (PSM+SPM) & 99.1 & 100.0 & 100.0 & 95.0 & 90.0 & 73.4\\
Reverse training & 88.5 & 95.0 & 94.0 & 84.9 & 77.4 & 64.7\\
SPM & 100.0 & 100.0 & 97.6 & 82.4 & 61.3 & 72.5\\
SPT & 95.0 & 98.8 & 97.6 & 93.8 & 92.4 & 72.7\\
\rowcolor{oursbg} \textbf{\method{} (ours)} & 83.8 & 96.2 & 95.0 & 87.9 & 85.0 & 64.4\\
\bottomrule
\end{tabular}
\end{table}

\subsection{Confidence Intervals}
\Cref{tab:ci} gives $95\%$ bootstrap intervals for the reverse recall and the forward--reverse average of \method{}. With $40$ questions per direction, a typical interval spans about $20$ points, which is why we read small single-cell gaps with caution.

\begin{table}[H]
\caption{\textbf{Bootstrap confidence intervals for \method{}.} Reverse recall and forward--reverse average (\%) with $95\%$ percentile bootstrap intervals ($5000$ resamples).}
\label{tab:ci}
\centering
\small
\setlength{\tabcolsep}{4pt}
\begin{tabular}{lcccccc}
\toprule
 & \multicolumn{2}{c}{Fast-dLLM v2 7B} & \multicolumn{2}{c}{SDAR-8B} & \multicolumn{2}{c}{LLaDA2.0-mini} \\
\cmidrule(lr){2-3}\cmidrule(lr){4-5}\cmidrule(lr){6-7}
Benchmark & Reverse & Average & Reverse & Average & Reverse & Average \\
\midrule
Single & 76.7 [66.7, 85.8] & 76.6 [68.8, 83.7] & 72.5 [61.7, 82.5] & 75.5 [68.0, 82.8] & 54.2 [41.7, 66.7] & 69.0 [60.3, 77.4] \\
Multi-3 & 80.0 [71.7, 86.7] & 80.8 [73.9, 87.2] & 69.2 [59.2, 78.3] & 79.1 [72.3, 85.2] & 66.7 [54.2, 79.2] & 81.5 [73.8, 88.8] \\
Multi-5 & 65.8 [55.8, 75.0] & 72.9 [64.6, 80.8] & 77.5 [67.5, 86.7] & 85.5 [79.2, 90.9] & 64.2 [51.7, 75.8] & 79.6 [71.7, 87.1] \\
LongBio & 68.3 [54.2, 80.8] & 61.4 [51.0, 71.3] & 91.7 [86.7, 96.7] & 73.3 [64.4, 81.9] & 79.2 [66.7, 90.8] & 83.5 [75.6, 90.3] \\
SynthLang & 52.3 [50.0, 55.6] & 64.3 [57.1, 71.5] & 58.5 [52.1, 65.4] & 57.4 [49.1, 65.6] & 57.7 [47.1, 67.9] & 71.4 [63.2, 79.2] \\
SW-Work & 27.9 [16.5, 40.6] & 31.8 [22.8, 41.6] & 29.0 [17.9, 40.6] & 42.4 [32.4, 52.4] & 24.4 [13.1, 35.8] & 44.4 [34.3, 54.5] \\
\bottomrule
\end{tabular}
\end{table}

\subsection{Seed Variation}
\label{app:seeds}
\Cref{tab:main} uses seed $3407$. We rerun \method{} and SPT, the strongest baseline in overall reverse recall on every model, with seeds $42$ and $2025$ on nine cells of \cref{tab:main}. They cover all six benchmarks on Fast-dLLM~v2, the model with the smallest overall margin over SPT, the Single benchmark on all three models, where \method{} trails SPT in average on two of them, and SDAR-8B LongBio, the second setting of \cref{tab:ablation}. On LLaDA2.0-mini the LoRA initialization is the same for every seed, so its seeds change only the order of training views and the noise masks. All other settings follow \cref{app:setup}.

\Cref{tab:seeds} summarizes the three seeds and \cref{tab:seeds_raw} lists every run. \method{} has the higher mean reverse recall in all nine cells and the higher reverse recall in $25$ of the $27$ seed pairs. In eight cells it is higher on every seed, by $6.4$ to $32.6$ points on average. The exception is Fast-dLLM~v2 Single, where the mean gap is $0.3$ points and \method{} is higher only on seed $3407$, so we read this cell as a tie. On Fast-dLLM~v2, overall reverse recall is $56.1\pm1.4\%$ for \method{} and $40.1\pm2.2\%$ for SPT, higher for \method{} on every seed. The overall forward--reverse average is $59.9\pm2.9\%$ against $56.8\pm3.2\%$ and is higher on two of three seeds. On seed $2025$, SPT leads at $60.4\%$ versus $57.9\%$. SPT keeps the higher mean forward recall in all nine cells, and on Single it also keeps the higher mean average on Fast-dLLM~v2 and LLaDA2.0-mini.

The main seed does not systematically favor \method{}. Among the three seeds, the reverse-recall gap over SPT at seed $3407$ is the largest in two cells, the middle one in five, and the smallest in two.

\providecommand{\sd}[1]{{\scriptsize\,$\pm$\,#1}}
\begin{table}[H]
\caption{\textbf{Three-seed comparison with SPT} (seeds $3407$, $42$, $2025$). Mean\,$\pm$\,sample standard deviation (\%) over seeds. $\Delta$ is \method{} minus SPT, computed within each seed, and $k/3$ counts the seeds on which \method{} is higher. Bio avg.\ and Overall are computed from the rounded cells, as in \cref{tab:main}.}
\label{tab:seeds}
\centering
\small
\setlength{\tabcolsep}{3.2pt}
\renewcommand{\arraystretch}{1.05}
\resizebox{\textwidth}{!}{%
\begin{tabular}{lcccccccc}
\toprule
 & \multicolumn{2}{c}{Forward recall} & \multicolumn{3}{c}{Reverse recall} & \multicolumn{3}{c}{Forward--reverse average} \\
\cmidrule(lr){2-3}\cmidrule(lr){4-6}\cmidrule(lr){7-9}
Benchmark & \method{} & SPT & \method{} & SPT & $\Delta$ ($k/3$) & \method{} & SPT & $\Delta$ ($k/3$) \\
\midrule
\rowcolor{grouphead}\multicolumn{9}{l}{\textbf{Fast-dLLM v2 7B}}\\
Single & 76.5\sd{4.0} & 90.7\sd{4.1} & 71.1\sd{6.4} & 70.8\sd{5.8} & $+$0.3\sd{7.8} (1/3) & 73.8\sd{2.4} & 80.8\sd{4.6} & $-$7.0\sd{5.5} (0/3) \\
Multi-3 & 81.2\sd{0.4} & 90.0\sd{2.1} & 76.9\sd{3.9} & 62.0\sd{2.1} & $+$15.0\sd{3.8} (3/3) & 79.1\sd{2.0} & 76.0\sd{1.4} & $+$3.1\sd{2.9} (2/3) \\
Multi-5 & 82.7\sd{2.3} & 88.7\sd{2.5} & 67.8\sd{1.8} & 54.1\sd{1.4} & $+$13.6\sd{3.2} (3/3) & 75.2\sd{2.0} & 71.5\sd{0.6} & $+$3.7\sd{1.4} (3/3) \\
LongBio & 59.2\sd{9.2} & 61.4\sd{12.8} & 67.5\sd{1.4} & 59.4\sd{6.7} & $+$8.0\sd{7.5} (3/3) & 63.4\sd{5.0} & 60.4\sd{7.0} & $+$3.0\sd{10.8} (2/3) \\
SynthLang & 71.2\sd{6.6} & 85.8\sd{3.8} & 57.7\sd{5.0} & 25.1\sd{2.6} & $+$32.6\sd{4.7} (3/3) & 64.5\sd{1.6} & 55.5\sd{3.2} & $+$9.0\sd{4.8} (3/3) \\
SW-Work & 44.2\sd{7.5} & 56.4\sd{4.5} & 27.1\sd{8.7} & 13.5\sd{2.1} & $+$13.6\sd{7.6} (3/3) & 35.7\sd{5.9} & 35.0\sd{3.0} & $+$0.7\sd{4.8} (2/3) \\
\midrule
Bio avg. & 80.1\sd{1.6} & 89.8\sd{1.2} & 71.9\sd{3.2} & 62.3\sd{1.4} & $+$9.6\sd{2.1} (3/3) & 76.0\sd{0.9} & 76.1\sd{1.2} & 0.0\sd{1.2} (1/3) \\
Overall & 63.7\sd{4.5} & 73.4\sd{5.2} & 56.1\sd{1.4} & 40.1\sd{2.2} & $+$16.0\sd{3.5} (3/3) & 59.9\sd{2.9} & 56.8\sd{3.2} & $+$3.1\sd{5.2} (2/3) \\
\midrule
\rowcolor{grouphead}\multicolumn{9}{l}{\textbf{SDAR-8B}}\\
Single & 79.3\sd{2.4} & 92.4\sd{2.0} & 70.8\sd{1.4} & 50.6\sd{5.7} & $+$20.3\sd{5.4} (3/3) & 75.1\sd{1.2} & 71.5\sd{3.7} & $+$3.6\sd{4.7} (2/3) \\
LongBio & 52.6\sd{4.4} & 65.9\sd{3.2} & 89.7\sd{6.5} & 65.3\sd{7.7} & $+$24.5\sd{5.6} (3/3) & 71.1\sd{5.4} & 65.6\sd{5.5} & $+$5.5\sd{4.8} (3/3) \\
\midrule
\rowcolor{grouphead}\multicolumn{9}{l}{\textbf{LLaDA2.0-mini}}\\
Single & 83.4\sd{2.6} & 96.6\sd{1.6} & 58.1\sd{5.4} & 51.7\sd{5.1} & $+$6.4\sd{4.2} (3/3) & 70.7\sd{3.7} & 74.1\sd{3.3} & $-$3.4\sd{3.3} (0/3) \\
\bottomrule
\end{tabular}}
\end{table}

\begin{table}[t]
\caption{\textbf{Every run behind \cref{tab:seeds}.} Forward recall, reverse recall, and their average (\%). Seed $3407$ rows are the runs of \cref{tab:main,tab:fwd}.}
\label{tab:seeds_raw}
\centering
\small
\setlength{\tabcolsep}{6pt}
\renewcommand{\arraystretch}{0.95}
\begin{tabular}{llcccccc}
\toprule
 & & \multicolumn{3}{c}{\method{}} & \multicolumn{3}{c}{SPT} \\
\cmidrule(lr){3-5}\cmidrule(lr){6-8}
Benchmark & Seed & Fwd. & Rev. & Avg. & Fwd. & Rev. & Avg. \\
\midrule
\rowcolor{grouphead}\multicolumn{8}{l}{\textbf{Fast-dLLM v2 7B}}\\
Single & 3407 & 76.5 & 76.7 & 76.6 & 91.7 & 67.5 & 79.6 \\
 & 42 & 80.4 & 64.2 & 72.3 & 86.2 & 67.5 & 76.9 \\
 & 2025 & 72.5 & 72.5 & 72.5 & 94.2 & 77.5 & 85.8 \\
Multi-3 & 3407 & 81.6 & 80.0 & 80.8 & 88.8 & 64.2 & 76.5 \\
 & 42 & 81.2 & 72.5 & 76.9 & 92.5 & 61.7 & 77.1 \\
 & 2025 & 80.8 & 78.3 & 79.6 & 88.8 & 60.0 & 74.4 \\
Multi-5 & 3407 & 80.0 & 65.8 & 72.9 & 85.8 & 55.8 & 70.8 \\
 & 42 & 84.2 & 68.3 & 76.2 & 90.0 & 53.3 & 71.7 \\
 & 2025 & 83.8 & 69.2 & 76.5 & 90.4 & 53.3 & 71.9 \\
LongBio & 3407 & 54.4 & 68.3 & 61.4 & 48.3 & 63.3 & 55.8 \\
 & 42 & 69.8 & 68.3 & 69.1 & 62.2 & 51.7 & 56.9 \\
 & 2025 & 53.3 & 65.8 & 59.6 & 73.8 & 63.3 & 68.5 \\
SynthLang & 3407 & 76.2 & 52.3 & 64.3 & 85.0 & 25.0 & 55.0 \\
 & 42 & 73.8 & 58.5 & 66.1 & 82.5 & 22.5 & 52.5 \\
 & 2025 & 63.7 & 62.3 & 63.0 & 90.0 & 27.7 & 58.9 \\
SW-Work & 3407 & 35.6 & 27.9 & 31.8 & 51.3 & 11.7 & 31.5 \\
 & 42 & 49.6 & 35.4 & 42.5 & 57.9 & 15.8 & 36.9 \\
 & 2025 & 47.3 & 18.1 & 32.7 & 60.0 & 13.1 & 36.6 \\
\midrule
Bio avg. & 3407 & 79.4 & 74.2 & 76.8 & 88.8 & 62.5 & 75.6 \\
 & 42 & 81.9 & 68.3 & 75.1 & 89.6 & 60.8 & 75.2 \\
 & 2025 & 79.0 & 73.3 & 76.2 & 91.1 & 63.6 & 77.4 \\
Overall & 3407 & 61.4 & 55.7 & 58.6 & 68.4 & 40.6 & 54.5 \\
 & 42 & 68.8 & 57.6 & 63.2 & 73.1 & 37.7 & 55.4 \\
 & 2025 & 60.8 & 54.9 & 57.9 & 78.7 & 41.9 & 60.4 \\
\midrule
\rowcolor{grouphead}\multicolumn{8}{l}{\textbf{SDAR-8B}}\\
Single & 3407 & 78.4 & 72.5 & 75.5 & 94.1 & 52.5 & 73.3 \\
 & 42 & 82.0 & 70.0 & 76.0 & 90.2 & 44.2 & 67.2 \\
 & 2025 & 77.5 & 70.0 & 73.8 & 92.9 & 55.0 & 74.0 \\
LongBio & 3407 & 55.0 & 91.7 & 73.3 & 63.8 & 60.8 & 62.3 \\
 & 42 & 55.2 & 95.0 & 75.1 & 69.6 & 74.2 & 71.9 \\
 & 2025 & 47.5 & 82.5 & 65.0 & 64.3 & 60.8 & 62.6 \\
\midrule
\rowcolor{grouphead}\multicolumn{8}{l}{\textbf{LLaDA2.0-mini}}\\
Single & 3407 & 83.8 & 54.2 & 69.0 & 95.0 & 45.8 & 70.4 \\
 & 42 & 80.6 & 55.8 & 68.2 & 96.7 & 54.2 & 75.4 \\
 & 2025 & 85.8 & 64.2 & 75.0 & 98.1 & 55.0 & 76.6 \\
\bottomrule
\end{tabular}
\end{table}

\section{Additional Ablations}
\label{app:ablation}

\subsection{The Fully Masked Half}
\label{app:mask_schedule}
\Cref{tab:mask_schedule} isolates the fully masked half of the reverse view. Under $\mathrm{Beta}(3,1)$ masking alone, an $m$-token target span such as an entity name or title is fully masked with probability $\frac{3}{m+3}$, which falls as $m$ grows. On Biography, whose names have two or three words, $\mathrm{Beta}(3,1)$ alone raises the forward--reverse average by $2.3$ and $6.9$ points, and it also raises Fast-dLLM~v2 LongBio by $6.8$ points. On SDAR-8B LongBio it lowers the average by $6.7$ points, mostly through forward recall. On SW-Work, whose targets are multi-word work titles, reverse recall falls by $6.9$ points from $27.9\%$ to $21.0\%$ on Fast-dLLM~v2 and by $10.5$ points from $29.0\%$ to $18.5\%$ on SDAR-8B. The fully masked half therefore matters most for long targets, and we keep one mixture for all benchmarks instead of tuning it per benchmark.

\subsection{Block-Permutation Masking}
\label{app:inplace}
Block-permutation masking samples a block order $\pi$, lets a query block $q$ attend to clean block $k$ when $\mathrm{rank}_\pi(k)\le\mathrm{rank}_\pi(q)$ for clean queries and $\mathrm{rank}_\pi(k)<\mathrm{rank}_\pi(q)$ for noisy queries, hides random $16$-token segments of the context analogous to clue subsampling, and uses $\mathrm{Beta}(3,1)$ masking. \Cref{tab:v2cmp} gives the full $18$-cell comparison with \method{} from \cref{sec:ablation} under the same evaluation protocol and the same budget of $240$ views per entity. Folded views have higher reverse recall on LongBio and on the sparse MoE model LLaDA2.0-mini, and block-permutation masking has the higher forward--reverse average on Fast-dLLM~v2.

\begin{table}[H]
\caption{\textbf{The fully masked half of \method{}.} $\mathrm{Beta}(3,1)$ masking alone compared with the mixture used by \method{} ($50\%$ fully masked targets, $50\%$ $\mathrm{Beta}(3,1)$). Cells show forward\,/\,reverse\,/\,average word recall (\%), and $\Delta$ is $\mathrm{Beta}(3,1)$ alone minus \method{}. The targets are person names on Biography and LongBio and multi-word work titles on SW-Work.}
\label{tab:mask_schedule}
\centering
\small
\setlength{\tabcolsep}{4.5pt}
\begin{tabular}{llccc}
\toprule
Model & Benchmark (blocks) & \method{} & $\mathrm{Beta}(3,1)$ only & $\Delta$ Rev.\,/\,$\Delta$ Avg. \\
\midrule
Fast-dLLM v2 7B & Multi-3 ($2.7$) & 81.6\,/\,80.0\,/\,80.8 & 86.2\,/\,80.0\,/\,83.1 & $+0.0$\,/\,$+2.3$ \\
SDAR-8B & Multi-3 ($2.7$) & 89.0\,/\,69.2\,/\,79.1 & 92.1\,/\,80.0\,/\,86.0 & $+10.8$\,/\,$+6.9$ \\
Fast-dLLM v2 7B & LongBio ($3.65$) & 54.4\,/\,68.3\,/\,61.4 & 63.1\,/\,73.3\,/\,68.2 & $+5.0$\,/\,$+6.8$ \\
SDAR-8B & LongBio ($3.65$) & 55.0\,/\,91.7\,/\,73.3 & 43.1\,/\,90.0\,/\,66.6 & $-1.7$\,/\,$-6.7$ \\
\midrule
Fast-dLLM v2 7B & SW-Work ($9.7$) & 35.6\,/\,27.9\,/\,31.8 & 46.9\,/\,21.0\,/\,34.0 & $-6.9$\,/\,$+2.2$ \\
SDAR-8B & SW-Work ($9.7$) & 55.8\,/\,29.0\,/\,42.4 & 61.9\,/\,18.5\,/\,40.2 & $-10.5$\,/\,$-2.2$ \\
\bottomrule
\end{tabular}
\end{table}

\begin{table}[t]
\caption{\textbf{Folded views versus block-permutation masking} under the protocol and budget of \cref{tab:main}. Each cell is reverse\,/\,average word recall (\%).}
\label{tab:v2cmp}
\centering
\small
\setlength{\tabcolsep}{3.6pt}
\begin{tabular}{lcccccccc}
\toprule
Method & Single & Multi-3 & Multi-5 & Bio avg. & LongBio & SynthLang & SW-Work & Overall \\
\midrule
\multicolumn{9}{l}{\textit{Fast-dLLM v2 7B}}\\[1pt]
Block permutation & 65.8\,/\,74.4 & 78.3\,/\,84.4 & 71.7\,/\,80.0 & 71.9\,/\,79.6 & 65.0\,/\,73.3 & 53.5\,/\,64.9 & 21.0\,/\,34.4 & 52.9\,/\,63.1 \\
\rowcolor{oursbg} \textbf{\method{} (ours)} & 76.7\,/\,76.6 & 80.0\,/\,80.8 & 65.8\,/\,72.9 & 74.2\,/\,76.8 & 68.3\,/\,61.4 & 52.3\,/\,64.3 & 27.9\,/\,31.8 & 55.7\,/\,58.6 \\
\midrule
\multicolumn{9}{l}{\textit{SDAR-8B}}\\[1pt]
Block permutation & 70.0\,/\,74.3 & 68.3\,/\,80.0 & 64.2\,/\,79.2 & 67.5\,/\,77.8 & 60.0\,/\,64.6 & 56.5\,/\,62.6 & 7.7\,/\,27.3 & 47.9\,/\,58.1 \\
\rowcolor{oursbg} \textbf{\method{} (ours)} & 72.5\,/\,75.5 & 69.2\,/\,79.1 & 77.5\,/\,85.5 & 73.1\,/\,80.0 & 91.7\,/\,73.3 & 58.5\,/\,57.4 & 29.0\,/\,42.4 & 63.1\,/\,63.3 \\
\midrule
\multicolumn{9}{l}{\textit{LLaDA2.0-mini}}\\[1pt]
Block permutation & 41.7\,/\,64.0 & 71.7\,/\,82.8 & 50.8\,/\,75.4 & 54.7\,/\,74.1 & 38.3\,/\,62.2 & 60.0\,/\,71.9 & 9.4\,/\,40.5 & 40.6\,/\,62.2 \\
\rowcolor{oursbg} \textbf{\method{} (ours)} & 54.2\,/\,69.0 & 66.7\,/\,81.5 & 64.2\,/\,79.6 & 61.7\,/\,76.7 & 79.2\,/\,83.5 & 57.7\,/\,71.4 & 24.4\,/\,44.4 & 55.8\,/\,69.0 \\
\bottomrule
\end{tabular}
\end{table}

\subsection{Title-Repeating Sentences}
\label{app:title}
Some SW-Work and SynthLang documents repeat the entity's title or name verbatim after block~$0$. In SW-Work, $59.1\%$ of training documents ($39/66$) contain at least one such sentence, but only $8.5\%$ of the sentences after block~$0$ ($52/611$) and $5.3\%$ of the two queried clue sentences per document ($7/132$) do. In SynthLang, $13.1\%$ of documents ($18/137$) contain one, and in Biography and LongBio no sentence does ($0/2{,}781$). In a reverse view, such a sentence would show the answer to the target block, so \method{} skips such sentences whenever another clue remains. The documents themselves are not changed, and the baselines train on the same documents.

\section{Analyses}
\label{app:analyses}

\subsection{Activation Patching}
\label{app:patching}
\begin{figure}[H]
\centering
\includegraphics[width=0.48\textwidth]{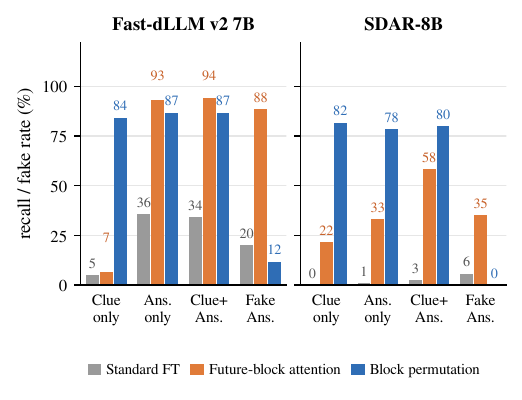}
\caption{\textbf{Activation patching on Multi-3} across the top third of the layers on $40$ reverse questions. \emph{Clue only} patches the clue tokens and \emph{Ans.\ only} the trailing \texttt{Answer:} span, which separates the shift-$1$ readout of Fast-dLLM~v2 from the clues. \emph{Fake Ans.} patches the \texttt{Answer:} span from a name-prefixed source prompt whose name was replaced and reports word recall of the replaced name. Standard fine-tuning has no ready reverse readout and stays at $0.0$--$5.0\%$ with clues only.}
\label{fig:patching}
\end{figure}

\Cref{fig:patching} compares Standard FT, two-stream future-block attention, which scores $6.7\%$ and $1.7\%$ unpatched reverse recall on Fast-dLLM~v2 and SDAR-8B, and the echo-free block-permutation masking of \cref{app:inplace} on Multi-3, patching top-third-layer activations from aligned source prompts that place the true or replaced name before the question's clues and \texttt{Answer:} span.

\subsection{Layer-Wise Representation Alignment}
\label{app:repr}
\begin{figure}[H]
\centering
\includegraphics[width=0.5\textwidth]{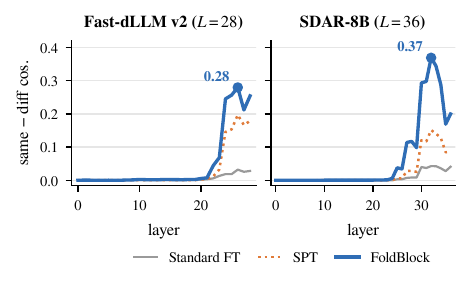}
\caption{\textbf{Layer-wise representation alignment on Multi-5.} Same-person minus different-person cosine similarity between clean forward and fully masked reverse name-block states, matching \cref{tab:repr}. Alignment stays near zero in the lower two thirds of the network and emerges in the top layers, where \method{} peaks highest.}
\label{fig:b1}
\end{figure}

For each person in Biography Multi-5, we extract the mean hidden state over the name-block positions at every layer under two inputs, the clean document and a reverse prompt with clues followed by a fully masked name block. \Cref{fig:b1} and \cref{tab:repr} report the same-person minus different-person cosine similarity. Through the lower two thirds of the network the gap stays near zero, at most $0.001$ at layer $L/3$. Alignment appears only in the top third, at layers $22$--$28$ on Fast-dLLM~v2 and $27$--$36$ on SDAR-8B, where \method{} peaks higher than SPT at $0.280$ versus $0.197$ on Fast-dLLM~v2 and $0.369$ versus $0.151$ on SDAR-8B.

\begin{table}[H]
\caption{\textbf{Layer-wise representation alignment.} Same-person minus different-person cosine similarity between the clean and masked reading of the name block.}
\label{tab:repr}
\centering
\small
\begin{tabular}{lcccc}
\toprule
 & \multicolumn{2}{c}{Fast-dLLM v2 7B ($L=28$)} & \multicolumn{2}{c}{SDAR-8B ($L=36$)} \\
\cmidrule(lr){2-3}\cmidrule(lr){4-5}
Weights & at $L/3$ & peak (layer) & at $L/3$ & peak (layer) \\
\midrule
Standard FT & 0.0009 & 0.032 (26) & 0.0004 & 0.043 (32) \\
SPT & 0.0009 & 0.197 (26) & 0.0003 & 0.151 (32) \\
\rowcolor{oursbg}\textbf{\method{} (ours)} & 0.0010 & \textbf{0.280 (26)} & 0.0004 & \textbf{0.369 (32)} \\
\bottomrule
\end{tabular}
\end{table}

\subsection{Reverse Recall by Block Distance}
\label{app:distance}
\Cref{tab:distance} groups the main-run reverse answers by the smallest block distance $d$ between the entity name and any queried clue in the training document. Standard fine-tuning stays below $10\%$ in every bin with more than two questions, including the $d=0$ bins, where one clue shares a block with the name; a single same-block clue does not uniquely identify the entity among the $40$, and the remaining clues lie in later blocks. \method{} stays high wherever a bin has more than a handful of questions. On SDAR-8B LongBio it reaches $93.3\%$ reverse recall on the $15$ questions whose nearest clue is two blocks away.

\begin{table}[H]
\caption{\textbf{Reverse recall (\%) by the smallest block distance $d$ between the name and a queried clue.} $n$ is the number of questions in each bin. No Multi-5 question has $d=2$, and no SDAR-8B LongBio question has $d=0$.}
\label{tab:distance}
\centering
\small
\setlength{\tabcolsep}{6pt}
\begin{tabular}{lllrccc}
\toprule
Benchmark & Model & $d$ & $n$ & Standard FT & SPT & \method{} \\
\midrule
Multi-5 & Fast-dLLM v2 7B & 0 & 2 & 50.0 & 100.0 & 33.3 \\
 & & 1 & 38 & 2.6 & 53.5 & 67.5 \\
 & SDAR-8B & 0 & 20 & 0.0 & 53.3 & 75.0 \\
 & & 1 & 20 & 5.0 & 61.7 & 80.0 \\
 & LLaDA2.0-mini & 0 & 4 & 0.0 & 66.7 & 58.3 \\
 & & 1 & 36 & 0.0 & 49.1 & 64.8 \\
\midrule
LongBio & Fast-dLLM v2 7B & 0 & 14 & 0.0 & 57.1 & 76.2 \\
 & & 1 & 25 & 9.3 & 69.3 & 66.7 \\
 & & 2 & 1 & 0.0 & 0.0 & 0.0 \\
 & SDAR-8B & 1 & 25 & 2.7 & 64.0 & 90.7 \\
 & & 2 & 15 & 0.0 & 55.6 & 93.3 \\
 & LLaDA2.0-mini & 0 & 14 & 0.0 & 0.0 & 88.1 \\
 & & 1 & 25 & 1.3 & 4.0 & 73.3 \\
 & & 2 & 1 & 0.0 & 100.0 & 100.0 \\
\bottomrule
\end{tabular}
\end{table}

\subsection{Error Analysis on SW-Work}
\label{app:errors}
\Cref{tab:errors} sorts the $40$ reverse answers of \method{} on SW-Work. No answer is empty. Most errors name another work or output an attribute value instead of a title, which fits the near-duplicate attributes that distinct works share in this benchmark.

\begin{table}[H]
\caption{\textbf{Error analysis on SW-Work.} Reverse answers of \method{} on the $40$ reverse questions, by category.}
\label{tab:errors}
\centering
\small
\begin{tabular}{lcccccc}
\toprule
Model & Correct & Other work & Attribute value & Partial match & Empty & Other \\
\midrule
Fast-dLLM v2 7B & 8 & 10 & 14 & 8 & 0 & 0 \\
SDAR-8B & 5 & 13 & 9 & 13 & 0 & 0 \\
LLaDA2.0-mini & 3 & 6 & 19 & 12 & 0 & 0 \\
\bottomrule
\end{tabular}
\end{table}

\section{Complete Robustness Results}
\label{app:robust}
\Cref{tab:robust} lists the question-perturbation results behind \cref{fig:robust}, and \cref{tab:swap} lists the clue-swap results on Biography Multi-5. In both tests \method{} stays above SPT and answers with the owner of the clues.

\begin{table}[H]
\caption{\textbf{Robustness of reverse recall (\%) to changes in the question.} \emph{Orig.}\ repeats \cref{tab:main} (except $^\dagger$ rows), \emph{Paraphr.}\ averages three rephrasings, \emph{Reword} rewords the clue predicates, \emph{1 clue} keeps one clue, and \emph{Attr.}\ asks for an earlier-block attribute from a later-block one. $^\dagger$Retrained with the same settings.}
\label{tab:robust}
\centering
\small
\setlength{\tabcolsep}{6pt}
\begin{tabular}{llccccc}
\toprule
 & Method & Orig. & Paraphr. & Reword & 1 clue & Attr. \\
\midrule
\multirow{3}{*}{\shortstack[l]{Fast\\Multi-5}} & Standard FT$^\dagger$ & 0.8 & 1.1 & 0.0 & 3.3 & 12.5 \\
 & SPT & 55.8 & 56.1 & 50.8 & 35.8 & 67.9 \\
 & \cellcolor{oursbg}\textbf{\method{}} & \cellcolor{oursbg}\textbf{65.8} & \cellcolor{oursbg}\textbf{69.7} & \cellcolor{oursbg}\textbf{66.7} & \cellcolor{oursbg}\textbf{41.7} & \cellcolor{oursbg}\textbf{90.0} \\
\midrule
\multirow{3}{*}{\shortstack[l]{SDAR\\Multi-5}} & Standard FT$^\dagger$ & 2.5 & 4.4 & 2.5 & 2.5 & 13.3 \\
 & SPT & 57.5 & 54.4 & 59.2 & 20.8 & 61.3 \\
 & \cellcolor{oursbg}\textbf{\method{}} & \cellcolor{oursbg}\textbf{77.5} & \cellcolor{oursbg}\textbf{67.5} & \cellcolor{oursbg}\textbf{81.7} & \cellcolor{oursbg}\textbf{40.0} & \cellcolor{oursbg}\textbf{92.5} \\
\midrule
\multirow{3}{*}{\shortstack[l]{LLaDA2.0\\Multi-5}} & Standard FT & 0.0 & 2.8 & 0.8 & 1.7 & 8.8 \\
 & SPT & 50.8 & 55.3 & 47.5 & 16.7 & 87.5 \\
 & \cellcolor{oursbg}\textbf{\method{}} & \cellcolor{oursbg}\textbf{64.2} & \cellcolor{oursbg}\textbf{70.8} & \cellcolor{oursbg}\textbf{72.5} & \cellcolor{oursbg}\textbf{35.8} & \cellcolor{oursbg}\textbf{95.0} \\
\midrule
\multirow{3}{*}{\shortstack[l]{Fast\\LongBio}} & Standard FT$^\dagger$ & 3.3 & 2.5 & 1.7 & 0.0 & 2.5 \\
 & SPT & 63.3 & 78.1 & 83.3 & 45.0 & 60.0 \\
 & \cellcolor{oursbg}\textbf{\method{}} & \cellcolor{oursbg}\textbf{68.3} & \cellcolor{oursbg}\textbf{88.6} & \cellcolor{oursbg}\textbf{93.3} & \cellcolor{oursbg}\textbf{65.8} & \cellcolor{oursbg}\textbf{75.0} \\
\midrule
\multirow{3}{*}{\shortstack[l]{SDAR\\LongBio}} & Standard FT$^\dagger$ & 0.8 & 1.9 & 2.5 & 1.7 & 0.0 \\
 & SPT & 60.8 & 60.0 & 61.7 & 32.5 & 22.5 \\
 & \cellcolor{oursbg}\textbf{\method{}} & \cellcolor{oursbg}\textbf{91.7} & \cellcolor{oursbg}\textbf{94.7} & \cellcolor{oursbg}\textbf{97.5} & \cellcolor{oursbg}\textbf{75.0} & \cellcolor{oursbg}\textbf{60.0} \\
\midrule
\multirow{3}{*}{\shortstack[l]{LLaDA2.0\\LongBio}} & Standard FT & 0.8 & 2.5 & 1.7 & 0.8 & 0.0 \\
 & SPT & 5.0 & 25.0 & 33.3 & 0.8 & 17.5 \\
 & \cellcolor{oursbg}\textbf{\method{}} & \cellcolor{oursbg}\textbf{79.2} & \cellcolor{oursbg}\textbf{76.9} & \cellcolor{oursbg}\textbf{83.3} & \cellcolor{oursbg}\textbf{59.2} & \cellcolor{oursbg}\textbf{65.0} \\
\bottomrule
\end{tabular}
\end{table}

\begin{table}[H]
\caption{\textbf{Clue-swap test on Biography Multi-5.} Reverse word recall (\%) on $40$ questions. In the swapped condition the clues of another person replace the original ones, and answers are scored against the original person and against the clue owner. \emph{Own clues} repeats \cref{tab:main} (except $^\dagger$ rows). $^\dagger$Retrained with the same settings.}
\label{tab:swap}
\centering
\small
\begin{tabular}{llcccc}
\toprule
Model & Method & Own clues & No clues & Swapped $\to$ original & Swapped $\to$ clue owner \\
\midrule
\multirow{3}{*}{Fast-dLLM v2 7B} & Standard FT$^{\dagger}$ & 0.8 & 0.0 & 5.0 & 0.0 \\
 & SPT & 55.8 & 1.7 & 1.7 & 55.8 \\
 & \cellcolor{oursbg}\textbf{\method{}} & \cellcolor{oursbg}\textbf{65.8} & \cellcolor{oursbg}1.7 & \cellcolor{oursbg}0.0 & \cellcolor{oursbg}\textbf{67.5} \\
\midrule
\multirow{3}{*}{SDAR-8B} & Standard FT$^{\dagger}$ & 2.5 & 1.7 & 0.0 & 1.7 \\
 & SPT & 57.5 & 4.2 & 3.3 & 52.5 \\
 & \cellcolor{oursbg}\textbf{\method{}} & \cellcolor{oursbg}\textbf{77.5} & \cellcolor{oursbg}2.5 & \cellcolor{oursbg}0.0 & \cellcolor{oursbg}\textbf{75.0} \\
\midrule
\multirow{3}{*}{LLaDA2.0-mini} & Standard FT & 0.0 & 0.0 & 0.0 & 0.8 \\
 & SPT & 50.8 & 0.0 & 0.8 & 55.0 \\
 & \cellcolor{oursbg}\textbf{\method{}} & \cellcolor{oursbg}\textbf{64.2} & \cellcolor{oursbg}0.0 & \cellcolor{oursbg}0.8 & \cellcolor{oursbg}\textbf{65.8} \\
\bottomrule
\end{tabular}
\end{table}

\section{Cost and General Capability}
\label{app:costgen}

\subsection{Cost and Prefix KV-Cache Parity}
\label{app:cost}
\Cref{tab:cost} reports training cost and prefix KV-cache parity on the $80$ questions of Biography Multi-5. After merging, \method{} weights have the same structure as those of standard fine-tuning, with no added parameters, so inference cost is unchanged. Turning the prefix KV cache on or off leaves the score unchanged on $80/80$ SDAR-8B questions and $77/80$ Fast-dLLM~v2 questions. During training, the single-stream reverse view lowers peak memory by $63\%$ relative to feeding the same folded sequence to the native two-stream objective, from $77.6$ to $28.6$\,GiB, and makes training $1.8$--$2.04\times$ faster.

\begin{table}[H]
\caption{\textbf{Training cost and prefix KV-cache parity} on Biography Multi-5 ($80$ questions, single A800-80GB). After the LoRA weights are merged, \method{} has the same architecture as standard fine-tuning, so its inference cost is the same. \emph{KV-cache agreement} counts the questions whose score is unchanged when the prefix KV cache is turned off.}
\label{tab:cost}
\centering
\small
\begin{tabular}{llccc}
\toprule
Model & Method & Added params & Train s/step & KV-cache agreement \\
\midrule
Fast-dLLM v2 7B & Standard FT & 0 & 0.419 & 80/80 \\
\rowcolor{oursbg} Fast-dLLM v2 7B & \textbf{\method{} (ours)} & 0 & 0.450 & 77/80 \\
\midrule
SDAR-8B & Standard FT & 0 & 0.602 & 80/80 \\
\rowcolor{oursbg} SDAR-8B & \textbf{\method{} (ours)} & 0 & 0.643 & 80/80 \\
\bottomrule
\end{tabular}
\end{table}

\subsection{General Capability and Format Drift}
\label{app:general}
\begin{figure}[H]
\centering
\includegraphics[width=0.62\textwidth]{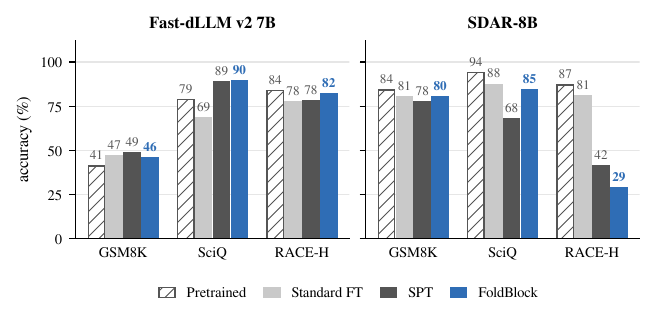}
\caption{\textbf{General capability after Biography Multi-5 fine-tuning.} \method{} raises mean accuracy over standard fine-tuning on Fast-dLLM~v2 from $64.3\%$ to $72.5\%$ and stays within $3$ points of standard fine-tuning on SDAR-8B at $80.2\%$ on GSM8K and $84.5\%$ on SciQ. Constraining SDAR-8B RACE-H to A/B/C/D recovers $86.0\%$, as detailed in \cref{tab:raceh_drift}.}
\label{fig:general}
\end{figure}

\Cref{fig:general} and \cref{tab:general} report GSM8K~\citep{cobbe2021gsm8k} ($n=500$, greedy, up to $256$ tokens), SciQ~\citep{welbl2017sciq} ($n=200$), and RACE-H~\citep{lai2017race} ($n=200$) after Biography Multi-5 fine-tuning. \Cref{tab:raceh_drift} separates format drift from capability loss on SDAR-8B by comparing free-form RACE-H decoding with single-letter A/B/C/D constrained decoding for checkpoints trained on LongBio and Multi-5.

\begin{table}[H]
\caption{\textbf{General capability} (\%) after Biography Multi-5 fine-tuning on GSM8K ($n=500$), SciQ ($n=200$), and RACE-H ($n=200$). Best fine-tuned result per column and model in bold.}
\label{tab:general}
\centering
\small
\renewcommand{\arraystretch}{0.92}
\begin{tabular}{llcccc}
\toprule
Model & Weights & GSM8K & SciQ & RACE-H & Mean \\
\midrule
\multirow{4}{*}{Fast-dLLM v2 7B} & Pretrained base & 41.2 & 79.0 & 84.0 & 68.1 \\
 & Standard FT & 46.8 & 68.5 & 77.5 & 64.3 \\
 & SPT & \textbf{48.8} & 89.0 & 78.0 & 71.9 \\
 & \cellcolor{oursbg}\textbf{\method{} (ours)} & \cellcolor{oursbg}46.0 & \cellcolor{oursbg}\textbf{89.5} & \cellcolor{oursbg}\textbf{82.0} & \cellcolor{oursbg}\textbf{72.5} \\
\midrule
\multirow{4}{*}{SDAR-8B} & Pretrained base & 84.2 & 94.0 & 87.0 & 88.4 \\
 & Standard FT & \textbf{80.6} & \textbf{87.5} & \textbf{81.0} & \textbf{83.0} \\
 & SPT & 77.8 & 68.0 & 41.5 & 62.4 \\
 & \cellcolor{oursbg}\textbf{\method{} (ours)} & \cellcolor{oursbg}80.2 & \cellcolor{oursbg}84.5 & \cellcolor{oursbg}29.0 & \cellcolor{oursbg}64.6 \\
\bottomrule
\end{tabular}
\end{table}

\begin{table}[H]
\caption{\textbf{Format drift versus capability loss on LongBio and Multi-5} for SDAR-8B checkpoints on RACE-H ($n=200$). After biography fine-tuning, free-form decoding often slips into other formats, such as biography-style recitations on LongBio and, on Multi-5, prose summaries that do not begin with an option letter in $182/200$ \method{} outputs. Single-letter A/B/C/D constrained decoding restores accuracy to $86.0\%$ on Multi-5 and $81.0\%$ on LongBio. The base model scores $86.5\%$ in free-form accuracy here and $87.0\%$ in \cref{tab:general} because the two evaluations were batched differently.}
\label{tab:raceh_drift}
\centering
\small
\begin{tabular}{lccc}
\toprule
SDAR-8B checkpoint & Free-form acc. (\%) & Constrained A/B/C/D (\%) & Bio-recitation count (/200) \\
\midrule
Pretrained base & 86.5 & 85.5 & 0 \\
Standard FT (LongBio) & 66.0 & 85.0 & 51 \\
SPT (LongBio) & 7.0 & 78.5 & 118 \\
\rowcolor{oursbg} \textbf{\method{} (LongBio)} & 21.0 & 81.0 & 117 \\
\midrule
\rowcolor{oursbg} \textbf{\method{} (Multi-5)} & 29.0 & \textbf{86.0} & 0 \\
\bottomrule
\end{tabular}
\end{table}

\section{Proof of Proposition~\ref{prop:echo}}
\label{app:proof}
\begin{proof}
Say that a hidden state depends on $x^j$ when the computation graph contains a path from $x^j$ to it. In layer $1$, clean block $u_1$ attends to clean block $u_0=j$, so its layer-$1$ hidden states depend on $x^j$. If the layer-$i$ hidden states of clean block $u_i$ depend on $x^j$, then so do the layer-$(i+1)$ hidden states of $u_{i+1}$, which attends to $u_i$ in layer $i+1$. By induction, the layer-$\ell$ hidden states of clean block $u_\ell=k$ depend on $x^j$. In layer $\ell+1\le L$, noisy block $j$ attends to clean block $k$, whose keys and values are computed from these layer-$\ell$ states, so $h^{(\ell+1)}_j$ depends on $x^j$. The residual connection carries this dependence to $h^{(d)}_j$ for every $d$ with $\ell+1<d\le L$.
\end{proof}

\end{document}